\documentclass{article}

\PassOptionsToPackage{numbers, compress}{natbib}

\usepackage[main, final]{neurips_2026}
\usepackage{amsmath}

\usepackage[utf8]{inputenc} % allow utf-8 input
\usepackage[T1]{fontenc}    % use 8-bit T1 fonts
\usepackage{hyperref}       % hyperlinks
\usepackage{url}            % simple URL typesetting
\usepackage{graphicx}       % figures
\usepackage{booktabs}       % professional-quality tables
\usepackage{multirow}       % multirow cells in tables
\usepackage{amsfonts}       % blackboard math symbols
\usepackage{nicefrac}       % compact symbols for 1/2, etc.
\usepackage{microtype}      % microtypography
\usepackage[table]{xcolor}  % colors with table row coloring
\definecolor{chunkbg}{HTML}{F4F4F4}
\definecolor{ourbg}{HTML}{EBF1F9}
\usepackage{algorithm}
\usepackage{algorithmic}
\usepackage{amsthm}
\usepackage{amssymb}
\usepackage{placeins}
\usepackage{float}
\usepackage{wrapfig}        % figure-text wrap (used in §5.4, §5.5)
\usepackage{titlesec}       % tighten subsection / paragraph spacing
\usepackage[most]{tcolorbox}
\setcitestyle{numbers,square,citesep={,}}
\titlespacing*{\subsection}
  {0pt}{6pt plus 2pt minus 1pt}{3pt plus 1pt minus 1pt}
\titlespacing*{\paragraph}
  {0pt}{2pt plus 1pt minus 0pt}{0.5em}
\definecolor{promptbg}{HTML}{F7FAFD}
\definecolor{promptframe}{HTML}{8AA4C2}
\definecolor{prompttitle}{HTML}{1F4E79}
\newtcolorbox{promptbox}[1]{
  enhanced,
  breakable,
  colback=promptbg,
  colframe=promptframe,
  coltitle=white,
  colbacktitle=prompttitle,
  title=\textbf{#1},
  fonttitle=\small,
  fontupper=\small,
  boxrule=0.5pt,
  arc=2pt,
  left=6pt,
  right=6pt,
  top=5pt,
  bottom=5pt,
  before skip=6pt,
  after skip=6pt
}

\title{CWAGraph: Retrieving What Was Never Explicitly Identified by Graph-based RAG}

\author{%
  Zhitao Yin$^{1}$ \quad Ruiheng Zhu$^{2}$ \quad Ganlin Xu$^{1}$ \quad Hongru Hou$^{1}$ \quad Jiaqing Liang$^{1}$ \quad Deqing Yang$^{1}$\thanks{Corresponding author.} \\
  $^{1}$School of Data Science, Fudan University \\
  $^{2}$Department of Computer Science and Engineering, The Chinese University of Hong Kong \\
  \texttt{ztyin26@m.fudan.edu.cn}, \texttt{yangdeqing@fudan.edu.cn}
}

\begin{document}

\maketitle

\begin{abstract}

Unlike chunk-based Retrieval-Augmented Generation (RAG) methods, which retrieve information only from text passages, graph-based RAG methods improve their performance through entity-relation graphs. 
However, existing graph-based RAG methods typically represent graph facts under the Open World Assumption (OWA), where an absent edge (relation) means unknown rather than false. 
This principle is problematic for many closed corpora including technical manuals and regulations, where rules are generally stated through scope-bounded statements (such as ``all X, except Y'' or ``only Y'') named as \emph{local completeness statements} (LCSs) in this paper.
LCSs apply rules to every unmentioned in-scope entity which cannot be explicitly and completely represented by the OWA graph. 
To address this problem, we propose \textbf{CWAGraph}, which is a graph-based RAG framework augmented with a Closed World Assumption (CWA) layer representing local scope and boundaries for LCSs. The CWA layer 
identifies
which entities are governed by each statement and makes the corresponding closed-world evidence retrievable from those entities, 
thus enhancing the performance of question answering (QA) involving LCS (called as LCS resolution in this paper). 
To better evaluate RAG systems' performance on LCS resolution, 
we further introduce a new QA benchmark \textbf{SetQA}
consisting of 493 QA instances involving LCSs across two source domains and three difficulty levels. Our experiments on SetQA reveal that CWAGraph consistently outperforms chunk-based, long-context, and graph-based RAG baselines. Our code is available at \url{https://github.com/YinZT1/CWAGraph}
\end{abstract}

\section{Introduction}
\label{sec:intro}

Retrieval-Augmented Generation (RAG)~\citep{lewis2020retrieval,gao2023retrieval} has advanced knowledge-intensive tasks by coupling large language models (LLMs) with external knowledge retrieved at inference time, thereby improving factual grounding and generation quality. Standard RAG segments documents into fixed-length chunks retrieved via dense vector similarity~\citep{karpukhin2020dense}, overlooking the relationships between entities. In contrast, graph-based RAG methods, e.g., GraphRAG~\citep{edge2024graphrag}, LightRAG~\citep{guo2024lightrag}, HippoRAG~\citep{gutierrez2024hipporag}, and their successors, cast the corpus as a graph consisting of entities and relations, enabling cross-document reasoning and improving retrieval efficiency on the queries that require aggregating evidence across documents.

\begin{wrapfigure}{r}{0.46\textwidth}
\vspace{-10pt}
\centering
\includegraphics[width=\linewidth]{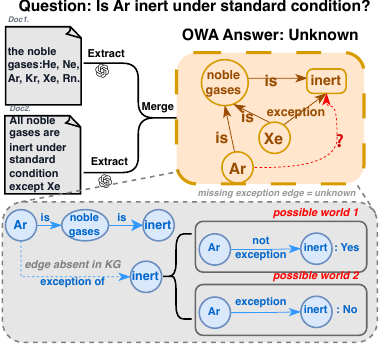}
\vspace{-12pt}
\caption{OWAGraph cannot resolve LCSs.}
\label{fig:overview}
\vspace{-8pt}
\end{wrapfigure}

However, existing graph-based RAG approaches~\citep{edge2024graphrag,guo2024lightrag} typically store structured knowledge in an entity--relation layer (graph) under the Open World Assumption (OWA), referred to as the \textbf{OWA layer} in this paper.
In OWA layer, a stored edge (relation) asserts a fact and an absent edge means an unknown rather than false fact~\citep{razniewski2024survey}, which is insufficient for the retrieval over closed corpora. In a closed corpus such as exemption clauses, regulatory standards, or technical manuals~\citep{hendrycks2021cuad,castelli2020techqa}, many rules are stated through scope-bounded statements, e. g., ``all X, except Y'' or ``only Y''. These statements define a local scope and a boundary within that scope, which are named as \emph{local completeness statements} (LCSs). For example, an LCS ``all noble gases are chemically inert under standard conditions, except xenon'' implies that argon (Ar) is in fact inert because ``the noble gases: He, Ne, Ar, Kr, Xe, Rn''. As shown in Figure~\ref{fig:overview}, this LCS is represented as ordinary triples \texttt{(noble gases, has\_property, inert)} and \texttt{(xenon, is\_exception\_to, inert)}. These triples encode the boundary 
(exception) case of xenon, but not the closed-world semantics that xenon is the only boundary case. Therefore, even if the OWA layer contains the relevant rule, hierarchy, and queried entities, it cannot be concluded from the graph that argon is also inert, because the absence of an argon-exception edge remains unknown rather than false. This failure is critical in closed corpus retrieval, where unmentioned in-scope cases often determine whether a rule applies.

\setlength{\columnsep}{6pt}
\setlength{\columnsep}{10pt}
To address this limitation, we propose a novel graph-based RAG framework \textbf{CWAGraph}, which augments the OWA layer with a dedicated \textbf{Closed World Assumption (CWA) layer}. Unlike knowledge graph (KG) completion~\citep{bordes2013translating,nickel2016review}, the designed CWA layer stores an LCS as a statement-level closed-world object and indexes it over its resolved scope, so that the original statement can be retrieved from any in-scope entity (including entities not named in the source), without asserting new edges in the OWA layer. The {CWA layer} contains three components (formalized in \S\ref{sec:prelim}): \emph{hierarchy} recovers the scoped universe, \emph{peer} validates scoped entities attached at a compatible granularity, and \emph{complement} keeps each statement self-contained by preserving its predicate, local boundary, and source evidence. Together, these structures recover the scope-and-boundary information that an OWA layer does not structurally preserve.

Furthermore, to better evaluate RAG systems' performance on question answering (QA) involving LCS that is called as LCS resolution in this paper, 
we construct \textbf{SetQA}, the first benchmark testing whether RAG systems can recover the closed-world structure declared by LCSs. Built from 1,373 documents across two source domains, SetQA contains 493 QA instances and spans three progressively harder task levels: \emph{Easy-level} decides whether a queried entity falls within the induced boundary; \emph{Medium-level} checks whether the resolved boundary can be unfolded into a set of covered entities; and \emph{Hard-level} checks whether this unfolding is exhaustive. Our experiments upon SetQA reveal that CWAGraph consistently outperforms both state-of-the-art chunk-based and graph-based RAG baselines.

In summary, our contributions in this paper include:

\noindent 1. We propose {CWAGraph} which augments the OWA layer with a dedicated CWA layer (hierarchy + peer + complement), making LCSs retrievable for in-scope entities not named in the source, without additional training.

\noindent 2. We construct a new benchmark {SetQA} for evaluating RAG systems' capabilities of recovering the closed-world structure declared by LCSs, which spans two source domains and three task levels.

\noindent 3. Our extensive experiments demonstrate that CWAGraph consistently outperforms chunk-based and graph-based RAG baselines on SetQA. Further analysis shows that CWAGraph's gains come from LCS resolution with addressable CWA records, rather than merely retrieving more text.

\section{Related Work}
\label{sec:related}

\paragraph{RAG and Graph-based Retrieval}
Standard RAG systems retrieve text chunks via dense vector similarity~\citep{lewis2020retrieval,gao2023retrieval},
with some extensions including agentic retrieval~\citep{yao2023react}
and long-context LLMs as an alternative to fine-grained retrieval~\citep{xu2024retrieval}.
Graph-based RAG methods replace flat retrieval with entity--relation graphs to enable cross-document reasoning: GraphRAG~\citep{edge2024graphrag} indexes the corpus as community-level summaries; LightRAG~\citep{guo2024lightrag} combines graph indexing with dual-level retrieval; HippoRAG~\citep{gutierrez2024hipporag}
uses personalized PageRank over an entity graph; HopRAG~\citep{liu2025hoprag}
augments retrieval with logical hops over passage graphs. Other structured RAG
variants, such as PathRAG, KAG, and PIKE-RAG, explore orthogonal retrieval and
reasoning pipelines~\citep{chen2025pathrag,liang2024kag,wang2025pikerag}. 
Related learning paradigms have also been explored in recommendation settings~\citep{hou2025heterogeneous,hou2026prorl}, which are orthogonal to the closed-world retrieval problem studied here.
These graph-based and structured RAG methods remain under OWA: an absent edge is unknown rather than false, so the local boundaries induced by LCSs are never first-class retrievable objects. Comparatively, our CWAGraph keeps the OWA layer for ordinary relational evidence and adds a dedicated CWA layer for scope-bounded boundaries.

\paragraph{Completeness Assumption in KGs}
Reasoning under closed-world or partially-closed assumptions has a long history
in knowledge representation. \citet{reiter1978closed} formalized the
CWA for deductive databases, and \citet{etzioni1997closed}
introduced local closed-world inference for planning. In the KG community,
AMIE~\citep{galarraga2013amie} mines logical rules under partial completeness,
and \citet{krompass2015type} use a local CWA for KG
embedding. More recent work specifies or predicts which parts of an existing KG
can be treated as complete~\citep{darari2013completeness,razniewski2024survey}.
These approaches annotate completeness over an already-constructed KG. We
instead extract local completeness declarations directly from raw texts, resolve their scope and boundary, and materialize them as a retrievable CWA layer for RAG.

\paragraph{KG Structural Extensions}
A separate line of work enriches KG representation rather than the world
assumption under which it is interpreted. Beyond RAG, prior work has long
studied higher-order KG representation, including hypergraph learning, $n$-ary
relation embeddings, hyper-relational KG embedding, and message
passing~\citep{zhou2006learning,wen2016representation,rosso2020beyond,galkin2020message}.
HyperGraphRAG~\citep{luo2025hypergraphrag}
generalizes binary edges to $n$-ary hyperedges to capture relations among more
than two entities. While this addresses representational arity, it remains
open-world, i. e., a missing hyperedge is still unknown rather than false. Our CWAGraph addresses an orthogonal axis (closure rather than arity), and we therefore do not include HyperGraphRAG as a baseline.

\section{From OWA Graphs to a CWA Layer}
\label{sec:prelim}
\vspace{-0.2cm}
\noindent\refstepcounter{definition}\textbf{Definition~\thedefinition: OWA and CWA Graph.}
\label{def:owa-graph}
A graph used in graph-based RAG is represented as
\[
\mathcal{G}=(E,R),
\]
where $E$ is the entity set and $R$ is the relation (edge) set. Under OWA, the stored edges are positive evidence and a missing edge means unknown~\citep{razniewski2024survey}. Under CWA, a \emph{scope} is declared complete: any in-scope entity absent from the stated side of a rule is inferred to belong to the \emph{complement}~\citep{reiter1978closed,etzioni1997closed}.

\noindent\refstepcounter{definition}\textbf{Definition~\thedefinition: Local Completeness Statement (LCS).}
\label{def:lcs}
An LCS $\sigma$ declares a scope $U_\sigma \subseteq E$, a predicate $\phi_\sigma$, and a set of explicitly identified entities $B_\sigma \subseteq U_\sigma$. Under CWA, $\sigma$ induces
\[
U_\sigma = B_\sigma \cup R_\sigma, \qquad R_\sigma \cap B_\sigma =\emptyset,
\]
where $R_\sigma$ represents the set of entities without explicit declaration but in the scope $U_\sigma$.
Recall the example in Figure~\ref{fig:overview}, $U_\sigma$ is the set of all noble gases, $\phi_\sigma$ is inertness, $B_\sigma=\{\mathrm{Xe}\}$, and $R_\sigma=\{\mathrm{He},\mathrm{Ne},\mathrm{Ar},\mathrm{Kr},\mathrm{Rn}\}$.

\noindent\refstepcounter{definition}\textbf{Definition~\thedefinition: Graph Representation in CWAGraph.}
\label{def:cwagraph}
In our CWAGraph, there exists a comprehensive graph represented as
\[
\mathcal{G}_{\mathrm{CWA}}=(E,R,H,P,C),
\]
where set $E,R$ constitute the graph's base OWA layer and set $H,P,C$ constitute the graph's CWA layer. Here $H$ stores hierarchy edges, $P$ stores same-granularity peer cues, and $C$ stores self-contained LCS constraints with their resolved scope and boundary side.

\noindent\refstepcounter{proposition}\textbf{Proposition~\theproposition: Finite k-hop OWA retrieval cannot resolve LCSs.}
\label{prop:deficit}
\emph{Let $\mathcal{N}_k(e;\mathcal{G})$ be the $k$-hop neighborhood of an entity $e$ in an OWA graph $\mathcal{G}$. For any finite $k$, $\sigma$ cannot be resolved for $R_\sigma$ from $\mathcal{N}_k(e;\mathcal{G})$ alone.} \textbf{Proof.} See Appendix~\ref{app:proof-prop1}.

\medskip
\noindent\refstepcounter{proposition}\textbf{Proposition~\theproposition: 
Hierarchy and complement are jointly necessary for resolving LCSs.}
\label{prop:minimal-decomposition}
 \textbf{Proof.} See Appendix~\ref{app:proof-prop2}.

\medskip
\noindent\textbf{Observation 1: Peer edges are necessary to detect and correct hierarchical errors.}
In practice, hierarchical errors may propagate, since an incorrect parent–child edge would misplace an entire subtree. Such errors can be detected and corrected by the independent signals from peer edges.

\section{Methodology}
\label{sec:method}
\begin{figure}[t]
\centering
\includegraphics[width=\textwidth]{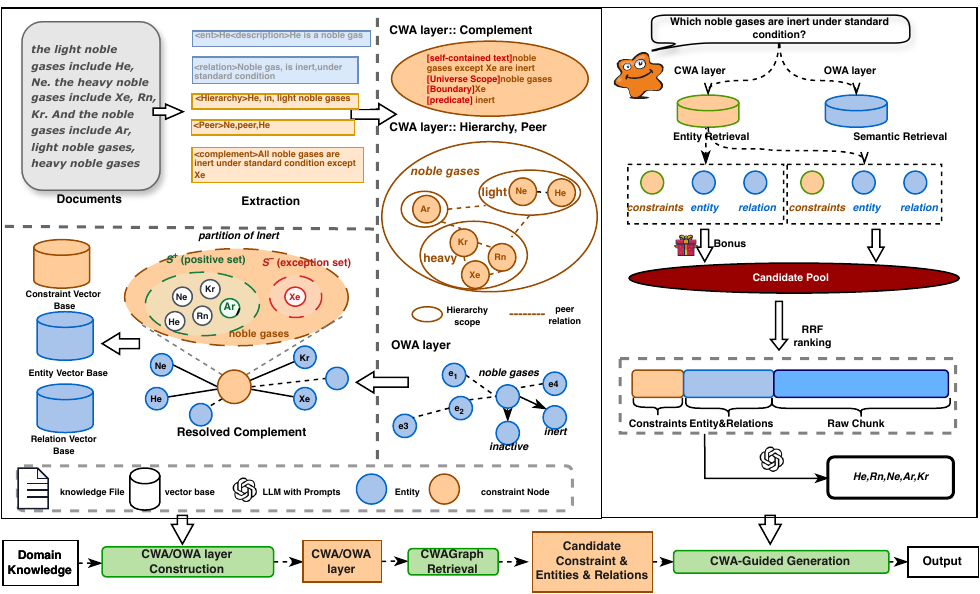}
\vspace{-0.2cm}
\caption{CWAGraph resolves LCSs into entity-addressable CWA layer structures for retrieval.}
\label{fig:method-overview}
\end{figure}

\vspace{-0.2cm}
As shown in Figure \ref{fig:method-overview}, our framework has two major stages. In \emph{offline} stage, the CWA layer and OWA layer are first constructed from text and stores the resolved results for retrieval. In \emph{online stage}, the framework retrieves results from both the CWA layer and OWA layer, then fuses the resulting evidence for generation.

\subsection{Construction Strategy}
\label{sec:construction}

To make each LCS retrievable from any in-scope entity, constructing the two layers of CWAGraph includes \emph{CWA Constraint Joint Extraction}, \emph{Local Completeness Statement Resolution}, and \emph{CWAGraph Storage}.

\paragraph{CWA Constraint Joint Extraction.}
We jointly extract ordinary knowledge triples (entities and relations) based on OWA and typed CWA constraints, i.e., \emph{Hierarchy}, \emph{Peer}, and \emph{Complement}, from each chunk $d$ in the corpus $\mathcal{K}$ through a single LLM call. The call returns $(E_d,R_d,H_d,P_d,C_d^{\mathrm{raw}})$.

\smallskip
\noindent\textbf{a) Hierarchy \& Peer.}\quad Given a document chunk $d$, CWAGraph extracts hierarchy constraints $H_d$ and peer constraints $P_d$. $H_d$ records membership from a specific entity to broader universal nodes. $P_d$ records the relations of the same granularity (peer edges), indicating that peer entities should be placed at the same hierarchy level. Taking Figure~\ref{fig:method-overview} as an example, a hierarchy edge is stored as $(\text{Ar},\texttt{in},\text{noble gases})$ and a peer edge is stored as $(\text{Ar},\texttt{peer},\text{Ne})$.

\smallskip
\noindent\textbf{b) Complement.}\quad CWAGraph extracts complement constraints $c$ as self-contained structured LCS records. Raw LCS evidence is often context-dependent due to implicit subjects, table structure, and other document-level context. The complement makes the LCS self-contained by explicitly recording its universe scope $u_c$, boundary $b_c$, predicate $\phi_c$, and source evidence $s_c$. In Figure~\ref{fig:method-overview}, ``all noble gases are inert under standard conditions except Xe'' is converted into
\begin{center}
\small
\texttt{[self-contained text]:} all noble gases are inert under standard conditions except Xe\\
\texttt{[universe scope]:} noble gases\quad \texttt{[boundary]:} Xe\quad \texttt{[predicate]:} is inert
\end{center}

\smallskip
\noindent\textbf{c) Entities \& Relations.}\quad While the CWA layer is constructed, the entities and relations $(E_d,R_d)$ of standard KG are also extracted from the same chunk. These knowledge triples are ordinary positive facts based on OWA and stored in the OWA layer. The extraction prompt template is provided in Appendix~\ref{app:prompt-extraction}.

\paragraph{LCS Resolution.}
This step turns the text references $u_c$ and $b_c$ into entity sets, so that the LCS applies to in-scope entities that the statement never names. It consists of three parts: conflict resolution, scope grounding, and boundary resolution.

\smallskip
\noindent\textbf{Conflict Resolution.}\quad Hierarchy edges extracted from different chunks can disagree, and a single wrong edge can misplace a whole subtree. CWAGraph resolves such conflicts with two rules. (i) \emph{Multiple parents}: an entity attached both to a category and to one of its sub-categories, as in $(A,\texttt{in},B)$, $(A,\texttt{in},C)$, and $(B,\texttt{in},C)$, keeps only one parent. (ii) \emph{Peer consistency}: a peer edge $(a,\texttt{peer},b)$ implies that $a$ and $b$ share a parent, which provides a check independent of the hierarchy edges. For conflicts that these rules cannot settle, an LLM reads the involved hierarchy and peer edges together with their source descriptions and deletes the wrong edges. The prompt is in Appendix~\ref{app:prompt-peer-pruning}. For example, suppose Xe is placed under heavy noble gases, while Kr is attached both to heavy noble gases and to noble gases. The peer edge $(\text{Kr},\texttt{peer},\text{Xe})$ indicates that Kr shares the parent of Xe, so the edge $(\text{Kr},\texttt{in},\text{noble gases})$ is removed.

Below, $\mathrm{Ground}(x)$ maps a text reference $x$ to its node in $H$ and returns this node together with all its descendants, and $\mathrm{Prune}(S)$ checks an entity set $S$ against the peer edges and removes the entities that they contradict.

\smallskip
\noindent\textbf{Scope Grounding.}\quad Scope grounding turns the universe reference into an entity set. CWAGraph first finds the entities related to $u_c$ in $H$ and $P$. It then grounds $u_c$ through the hierarchy into the entity set $U_c=\mathrm{Ground}(u_c)$ and applies peer-guided pruning to remove misplaced entities:
\[
\widehat U_c=\mathrm{Prune}(U_c).
\]

\smallskip
\noindent\textbf{Boundary Resolution.}\quad CWAGraph grounds the boundary reference in the same way and splits the universe scope into the boundary set $\widehat B_c$ and the remaining set $R_c$:
\[
B_c=\mathrm{Prune}(\mathrm{Ground}(b_c)),\qquad
R_c=\widehat U_c\setminus \widehat B_c,\qquad c^{*}=(c,\,\widehat U_c,\,\widehat B_c,\,R_c,s_c).
\]
The resolved complement $c^{*}$ thus instantiates the LCS $\sigma$ of Definition~\ref{def:lcs}. CWAGraph makes two further choices. It does not expand the LCS into implied OWA triples: $\widehat B_c$ and $R_c$ stay as fields of the CWA record, and the OWA layer is unchanged. It also keeps $\phi_c$ and $s_c$ as written, instead of mapping the predicate to a fixed mode such as allowed or prohibited, so the representation stays flexible.

\paragraph{CWAGraph Storage.}
To make each resolved LCS retrievable from its in-scope entities, CWAGraph stores the CWA layer separately from the OWA layer while sharing the same entity identifiers. The OWA layer stores ordinary positive entity-relation facts $(E,R)$, while the CWA layer stores the constraints in two forms. First, hierarchy and peer constraints are stored as typed binary edges over entities, like $(a,\texttt{in},b)$ and $(a_1,\texttt{peer},a_2)$. Second, each resolved complement $c^{*}$ is stored as a hyperedge-like constraint object, linking to all entities in the universe scope $\widehat U_{\text{c}}$ and preserving the boundary set $\widehat B_c$, the remaining set $R_c$ and the predicate $\phi_c$, the source evidence $s_c$.
\[
\begin{gathered}
\mathcal{S}_{\mathrm{CWA}}=(H,P,C^{*},A_{C\leftrightarrow E}),\quad
C^{*}=\{\,c_i^*\,\}_{i=1}^{m},\quad
c_i^*=(U_i,B_i,R_i,\phi_i,s_i),\\[-1pt]
A_{C\leftrightarrow E}
=
\{\,(c_i^*,e)\mid c_i^*=(U_i,B_i,R_i,\phi_i,s_c)\in C^*,\; e\in U_i\,\}.
\end{gathered}
\]
Here, $A_{C\leftrightarrow E}$ is an entity-addressing index for retrieval, not an additional semantic constraint. This storage supports queries from any in-scope entity to all LCSs governing it, and from a resolved complement to the full scope it covers, thus making LCSs retrievable from any in-scope entity without rewriting any existing OWA triples.

Step-by-step pseudocode for the offline construction stage is provided in Appendix~\ref{app:alg-construction}. And detailed symbol and operator definitions are provided in Appendix~\ref{app:operator-definitions}.

\subsection{Retrieval Strategy}
\label{sec:retrieval}

In this section, we introduce a dual retrieval strategy to pair the CWAGraph's structure, which can match user questions with relevant entities, relations, and closed-world constraints. Each retrieval module combines an entity-anchored path with a semantic path. The entity-anchored path starts from query entities, while the semantic path compensates for parsing or fuzzy-matching misses.

\paragraph{CWA Layer Retrieval.}
Given a query $q$, CWAGraph first extracts query entities and fuzzy-matches them to the stored entities, producing the matched entity set $E_q$. From $E_q$, the entity-anchored CWA path retrieves the resolved complements linked to these entities through the entity-addressing index $A_{C\leftrightarrow E}$, together with the local family context induced by hierarchy and peer constraints. The CWA semantic path retrieves resolved complements and CWA layer entities by cosine similarity. Each retrieved complement is represented by its self-contained text. The retrieved complements form the complement pool $\mathcal{Q}_{\mathrm{com}}(q)$, and the retrieved entities form the entity pool $\mathcal{Q}_{\mathrm{ent}}(q)$. For entity-anchored complements, we add a slight bonus during reranking, reflecting that these constraints are reached through the resolved LCS-to-entity links rather than by text similarity alone. The family context is not placed into either pool; it is carried forward to the generation stage.

\paragraph{OWA Layer Retrieval.}
In parallel, the OWA layer retrieves ordinary relational evidence from the storage. The anchored OWA path uses the same matched entities $ E_q$ to retrieve neighboring triples and entity descriptions, and the semantic OWA path retrieves additional entities and relations by similarity. The retrieved OWA entities are merged into $\mathcal{Q}_{\mathrm{ent}}(q)$, while the retrieved OWA relations form the relation pool $\mathcal{Q}_{\mathrm{rel}}(q)$.

\paragraph{Fusion / Rerank.}
Finally, each pool is ranked separately:
\[
\mathcal{R}(q)=\bigl(\mathrm{RRF}^{+}(\mathcal{Q}_{\mathrm{com}}(q)),\ \mathrm{RRF}(\mathcal{Q}_{\mathrm{ent}}(q)),\ \mathrm{RRF}(\mathcal{Q}_{\mathrm{rel}}(q))\bigr),
\]
where $\mathrm{RRF}$ ranks a pool by reciprocal-rank fusion~\citep{cormack2009reciprocal} of its BM25~\citep{robertson2009probabilistic} and cosine-similarity rankings, and $\mathrm{RRF}^{+}$ additionally gives entity-anchored complements a small bonus. Step-by-step pseudocode for the online retrieval stage is provided in Appendix~\ref{app:alg-retrieval}.

\subsection{Generation Strategy}
\label{sec:generation}

In this section, we introduce a CWA-guided generation strategy, which organizes evidence into typed context blocks rather than a flat retrieved list. This generation strategy includes \emph{CWA Layer Knowledge Fusion} and \emph{Final Generation Context}.

\paragraph{CWA Layer Knowledge Fusion.}
The CWA layer contributes two typed blocks: a complement block and a family block. The complement block contains the reranked LCS records from Section~\ref{sec:retrieval}. The family block contains the hierarchy and peer context associated with the retrieved complements. We select family entries by intersecting the family context with the universe scopes $\widehat U_c$ of the retrieved complements, so that the generator sees the local comparison structure without receiving the full hierarchy.

\paragraph{Final Generation Context.}
The final generation input concatenates four typed blocks:
\[
\mathrm{Context}(q)=\textsc{Family}\oplus\textsc{Complement}\oplus\textsc{OWA}\oplus\textsc{Chunk},
\]
where \textsc{Family} and \textsc{Complement} are the two CWA blocks above, \textsc{OWA} is the formatted OWA entity-relation evidence, \textsc{Chunk} is the remaining retrieved text chunks under the context budget, and $\oplus$ is ordered concatenation. The \textsc{Complement}, \textsc{OWA}, and \textsc{Chunk} blocks are filled from $\mathcal{R}(q)$ in rank order. Thus, the generator receives ordinary entity-relation evidence, source-level complement descriptions, and a family context selected by the resolved CWA layer, rather than a full materialization of all implied facts.
\section{Experiments}
\label{sec:exp}
\vspace{-0.2cm}
We conduct experiments to answer the following four research questions. \textbf{RQ1}: Whether CWAGraph improves LCS retrieval across source domains? \textbf{RQ2}: Can CWAGraph retrieve relevant LCSs and leverage them for implicit in-scope entities? \textbf{RQ3}: Which design choices of CWA layer drive performance gain more? \textbf{RQ4}: How much is the remaining headroom from replacing extracted $H,P$ and $C$ with oracle components?
\vspace{-0.2cm}
\subsection{Experimental Setup}
\label{sec:exp-setup}
\vspace{-0.2cm}
\begin{wrapfigure}[6]{r}{0.50\textwidth}
\vspace{-12pt}
\centering
\includegraphics[width=\linewidth]{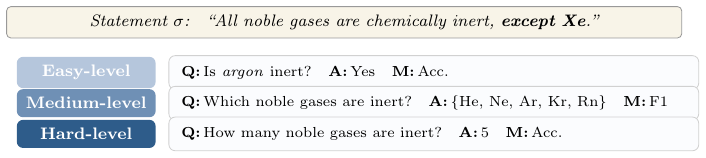}
\vspace{-16pt}
\caption{QA samples of SetQA derived from one LCS.}
\label{fig:setqa-example}
\vspace{-12pt}
\end{wrapfigure}
\paragraph{SetQA Construction}
Given that few QA samples involving LCSs exist in current RAG benchmarks, we specially construct \textbf{SetQA} that is the first benchmark dedicated to evaluate RAG systems' capabilities on the QA involving LCSs. 
We collect QA data of SetQA from two source domains: \textbf{Technical Manuals}, consisting of 1,000 technical documents, and \textbf{Food Safety Regulations}, consisting of 373 regulatory articles. 
We first use an LLM to extract candidate LCSs from documents, followed by manual verification. Following previous benchmarks stratifying questions by difficulty~\citep{clark2018arc}, we build three progressively harder levels of questions around verified LCSs in these sources. As illustrated in Figure~\ref{fig:setqa-example}, \textbf{Easy-level} questions test whether a resolved LCS can be used for an implicit in-scope entity. \textbf{Medium-level} questions test whether the system can recover the in-scope entities covered by the resolved boundary. \textbf{Hard-level} questions test whether this recovery is complete by asking for the exact size of the in-scope set.
Table~\ref{tab:setqa-stats} summarizes the statistics of SetQA, and its construction details are provided in Appendix~\ref{app:setqa-construction}.

\begin{table}[t]
\centering
\caption{SetQA's statistics.}
\label{tab:setqa-stats}
\setlength{\tabcolsep}{12pt}
\vspace{-0.2cm}
\begin{tabular}{lccccc}
\toprule
Source Domain & \#Docs & \#Qs & \#Easy & \#Medium & \#Hard \\
\midrule
Technical Manuals & 1,000 & 262 & 108 & 89 & 65 \\
Food Safety Regulations & 373 & 231 & 81 & 80 & 70 \\
\bottomrule
\end{tabular}
\end{table}

\paragraph{Baselines}
We compare CWAGraph against seven publicly available baselines. \textbf{Naive RAG}~\citep{lewis2020retrieval,gao2023retrieval} is the classic chunk-based RAG method; \textbf{Agentic RAG}~\citep{yao2023react} also adopts chunk-based index with LLM-based query decomposition and sufficiency checking; \textbf{Long-Context LLM} is a BM25-ranked~\citep{robertson2009probabilistic} whole-document retrieval baseline with a larger context budget; \textbf{LightRAG}~\citep{guo2024lightrag}, \textbf{GraphRAG}~\citep{edge2024graphrag}, \textbf{HopRAG}~\citep{liu2025hoprag}, and \textbf{HippoRAG}~\citep{gutierrez2024hipporag} are the graph-based RAG baselines based on OWA graphs. To ensure fair comparisons, all methods use the same source documents, context budget, answer-generation prompt, and evaluation prompt. We use \texttt{text-embedding-3-large} as the embedding model and \textbf{GPT-5.2} as the backbone LLM for graph construction, answer generation and evaluation. All parameters are reported in Appendix~\ref{app:exp-details}.

\paragraph{Evaluation Metrics}
Each SetQA level uses a metric matched to its answer form. \textbf{Easy-level Accuracy} is binary yes/no accuracy. \textbf{Medium-level F1} is set-level F1 against the gold applicable set, following set-level evaluation conventions for multi-answer QA~\citep{amouyal2023qampari}, with set alignment performed by an LLM judge~\citep{zheng2023judging}. \textbf{Hard-level Accuracy} is exact-match accuracy on the integer count of the applicable set. The three levels progressively test stronger forms of LCS application: Easy tests whether one queried entity can be placed under the LCS, Medium tests whether the applicable side can be partially recovered, and Hard tests whether it has been fully recovered. \textbf{Task-Macro Score} is the unweighted average of these three level scores.

For RQ2, \textbf{Hit@K} means whether the top-$K$ retrieved evidence contains the gold evidence. \textbf{Easy-level Accuracy $|$ Hit@5} measures answer accuracy on questions where \textbf{Hit@5} is true. Baseline Hit@K diagnostics at Medium and Hard levels are reported in Appendix~\ref{app:retrieval-diagnostics-medium-hard}.

Additional baseline settings, prompt templates, and LLM/token usage details are provided in Appendix~\ref{app:exp-details}, Appendix~\ref{app:prompt-templates}, and Appendix~\ref{app:llm-usage}, respectively.

\FloatBarrier
\subsection{Main Results (RQ1)}
\label{sec:rq1}

Table~\ref{tab:main-results} reports all compared methods' performance on the two domains of SetQA, from which we have the following observations and analysis.

\begin{table}[t]
\centering
\caption{All compared methods' performance on SetQA.}
\label{tab:main-results}
\small
\vspace{-0.2cm}
\setlength{\tabcolsep}{3.5pt}
\begin{tabular}{llcccc}
\toprule
Source Domain & Method & Task-Macro Score & Easy Acc. & Medium F1 & Hard Acc. \\
\midrule
\multirow{8}{*}{Technical Manuals} & \cellcolor{chunkbg}Naive RAG & \cellcolor{chunkbg}33.9 & \cellcolor{chunkbg}52.8 & \cellcolor{chunkbg}13.5 & \cellcolor{chunkbg}35.4 \\
 & \cellcolor{chunkbg}Agentic RAG & \cellcolor{chunkbg}37.0 & \cellcolor{chunkbg}59.3 & \cellcolor{chunkbg}14.7 & \cellcolor{chunkbg}36.9 \\
 & \cellcolor{chunkbg}Long-Context & \cellcolor{chunkbg}37.4 & \cellcolor{chunkbg}67.6 & \cellcolor{chunkbg}19.9 & \cellcolor{chunkbg}24.6 \\
 & LightRAG & 37.5 & 54.6 & 19.5 & 38.5 \\
 & GraphRAG & 22.6 & 25.0 & 16.7 & 26.2 \\
 & HopRAG & 26.7 & 49.1 & 14.2 & 16.9 \\
 & HippoRAG & 26.4 & 40.7 & 15.4 & 23.1 \\
 & \cellcolor{ourbg}\textbf{CWAGraph} & \cellcolor{ourbg}\textbf{79.6} & \cellcolor{ourbg}\textbf{92.6} & \cellcolor{ourbg}\textbf{69.4} & \cellcolor{ourbg}\textbf{76.9} \\
\midrule
\multirow{8}{*}{Food Safety Regulations} & \cellcolor{chunkbg}Naive RAG & \cellcolor{chunkbg}19.9 & \cellcolor{chunkbg}33.3 & \cellcolor{chunkbg}14.9 & \cellcolor{chunkbg}11.4 \\
 & \cellcolor{chunkbg}Agentic RAG & \cellcolor{chunkbg}16.2 & \cellcolor{chunkbg}35.8 & \cellcolor{chunkbg}8.6 & \cellcolor{chunkbg}4.3 \\
 & \cellcolor{chunkbg}Long-Context & \cellcolor{chunkbg}32.3 & \cellcolor{chunkbg}59.3 & \cellcolor{chunkbg}17.7 & \cellcolor{chunkbg}20.0 \\
 & LightRAG & 23.2 & 39.5 & 20.1 & 10.0 \\
 & GraphRAG & 22.7 & 55.6 & 8.8 & 10.0 \\
 & HopRAG & 14.0 & 25.9 & 7.4 & 8.6 \\
 & HippoRAG & 16.4 & 29.6 & 9.7 & 10.0 \\
 & \cellcolor{ourbg}\textbf{CWAGraph} & \cellcolor{ourbg}\textbf{64.3} & \cellcolor{ourbg}\textbf{81.5} & \cellcolor{ourbg}\textbf{65.7} & \cellcolor{ourbg}\textbf{45.7} \\
\bottomrule
\end{tabular}
\end{table}

\textbf{Overall comparison across methods.} CWAGraph obtains the highest {Task-Macro Score} in both source domains, improving over the strongest baseline from 37.5 to 79.6 on Technical Manuals and from 32.3 to 64.3 on Food Safety Regulations. Interestingly, existing graph-based RAG baselines often underperform chunk-based RAG methods, as their reliance on binary relational graphs based on OWA causes knowledge loss during extraction, lack of boundary semantics, and granularity fragmentation. 

\textbf{Comparison across question levels.} CWAGraph improves not only Easy-level decisions, but also Medium-level set recovery and Hard-level complete coverage. Its gain is largest on Medium-level F1, where the system must recover the in-scope entities covered by the LCS's resolved boundary.

\textbf{Comparison across source domains.} CWAGraph's advantage holds in the two domains, despite their different writing conventions and scope organization. It suggests that CWAGraph is not tied to one corpus format.Beyond these results, a more detailed case study of CWAGraph's remaining errors is provided in Appendix~\ref{app:case-study}.

\FloatBarrier
\subsection{Effectiveness of Evidence Retrieval (RQ2)}
\label{sec:rq2}

To answer RQ2, we compare all methods' performance on evidence (statement) retrieval and the answer accuracy based on retrieved evidence in Table~\ref{tab:rq2}.
\begin{table}[H]
\centering
\caption{Easy-level retrieval and conditional accuracy.}
\label{tab:rq2}
\small
\setlength{\tabcolsep}{3.5pt}
\vspace{-0.2cm}
\begin{tabular}{clcccc}
\toprule
Source Domain & Method & Hit@1 & Hit@5 & Easy Acc. & Easy Acc. $|$ Hit@5 \\
\midrule
\multirow{8}{*}{Technical Manuals} & \cellcolor{chunkbg}Naive RAG & \cellcolor{chunkbg}65.7 & \cellcolor{chunkbg}87.0 & \cellcolor{chunkbg}52.8 & \cellcolor{chunkbg}57.4 \\
 & \cellcolor{chunkbg}Agentic RAG & \cellcolor{chunkbg}52.8 & \cellcolor{chunkbg}78.7 & \cellcolor{chunkbg}59.3 & \cellcolor{chunkbg}64.7 \\
 & \cellcolor{chunkbg}Long-Context & \cellcolor{chunkbg}29.5 & \cellcolor{chunkbg}73.9 & \cellcolor{chunkbg}67.6 & \cellcolor{chunkbg}76.9 \\
 & LightRAG & 63.0 & 81.5 & 54.6 & 58.0 \\
 & GraphRAG & 33.3 & 45.4 & 25.0 & 46.9 \\
 & HopRAG & 35.5 & 66.8 & 49.1 & 47.2 \\
 & HippoRAG & 66.7 & 82.4 & 40.7 & 43.8 \\
 & \cellcolor{ourbg}\textbf{CWAGraph} & \cellcolor{ourbg}\textbf{74.1} & \cellcolor{ourbg}\textbf{98.1} & \cellcolor{ourbg}\textbf{92.6} & \cellcolor{ourbg}\textbf{92.5} \\
\midrule
\multirow{8}{*}{Food Safety Regulations} & \cellcolor{chunkbg}Naive RAG & \cellcolor{chunkbg}8.9 & \cellcolor{chunkbg}27.8 & \cellcolor{chunkbg}33.3 & \cellcolor{chunkbg}40.9 \\
 & \cellcolor{chunkbg}Agentic RAG & \cellcolor{chunkbg}6.2 & \cellcolor{chunkbg}21.0 & \cellcolor{chunkbg}35.8 & \cellcolor{chunkbg}41.2 \\
 & \cellcolor{chunkbg}Long-Context & \cellcolor{chunkbg}20.3 & \cellcolor{chunkbg}70.9 & \cellcolor{chunkbg}59.3 & \cellcolor{chunkbg}64.3 \\
 & LightRAG & 8.6 & 38.3 & 39.5 & 71.0 \\
 & GraphRAG & 34.6 & 45.7 & 55.6 & \textbf{86.5} \\
 & HopRAG & 33.8 & 58.0 & 25.9 & 45.5 \\
 & HippoRAG & 23.5 & 40.7 & 29.6 & 42.4 \\
 & \cellcolor{ourbg}\textbf{CWAGraph} & \cellcolor{ourbg}\textbf{77.8} & \cellcolor{ourbg}\textbf{96.3} & \cellcolor{ourbg}\textbf{81.5} & \cellcolor{ourbg}{83.3} \\
\bottomrule
\end{tabular}
\end{table}
The results reveal that CWAGraph performs the best on evidence retrieval as it achieves the highest Hit@5 in both source domains, while
several baselines retrieve the gold LCSs at moderate Hit@5 rates, especially Naive RAG, Long-Context, HopRAG, and HippoRAG on Technical Manuals. However, retrieving the raw statements is not sufficient, the methods must also resolve which entities the statements govern.

The results also show that evidence retrieval is not enough for satisfactory QA.
On Technical Manuals, Naive RAG reaches 87.0 Hit@5, but only achieves 57.4 Easy-level Accuracy; HippoRAG reaches 82.4 Hit@5 but only 43.8 conditional accuracy. CWAGraph keeps both numbers high, indicating that the retrieved LCS has been resolved into entity-addressable complement and family evidence rather than merely placed in context.
The same performance gap remains across domains: Long-Context achieves 70.9 Hit@5 yet only 64.3 conditional accuracy; HopRAG achieves 58.0 Hit@5 but 45.5 conditional accuracy. CWAGraph achieves 96.3 Hit@5 and 83.3 conditional accuracy. It implies the same conclusion across source domains that the QA failures on SetQA are not only attributed to evidence retrieval failures, but also to the failures of applying the retrieved LCSs to implicit in-scope entities.

\FloatBarrier
\subsection{Ablation Study (RQ3)}
\label{sec:rq3}

\begin{wrapfigure}[12]{r}{0.43\textwidth}
\vspace{-10pt}
\centering
\includegraphics[width=\linewidth]{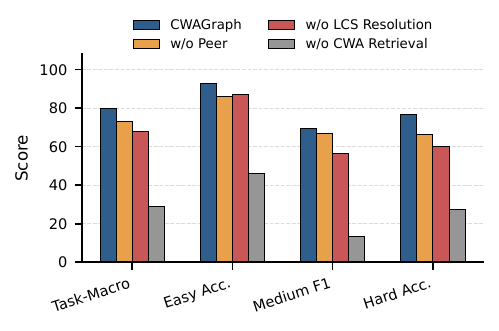}
\vspace{-20pt}
\caption{Ablation study results on Technical Manuals.}
\label{fig:ablation}
\vspace{-8pt}
\end{wrapfigure}

We focus on Technical Manuals to investigate the impacts of CWAGraph's key modules, where retrieval labels are richest and the structure can be diagnosed most clearly. Figure~\ref{fig:ablation} shows the ablation study results of Technical Manuals. We also report the ablation study results of Food Safety Regulations in Appendix~\ref{app:food-ablation}. 

\textbf{Impact of peer.} The results show that removing peer relations in the CWA layer lowers CWAGraph's Task-Macro Score from 79.6 to 73.0, showing that peer constraints provide an independent same-level comparison signal for validating hierarchy attachments during scope resolution.

\textbf{Impact of LCS resolution.} Removing LCS resolution causes a large Medium-level and Hard-level performance drop of CWAGraph, while Easy-level accuracy remains comparatively acceptable. It confirms that converting raw LCS records into entity-linked resolved complement objects is essential, beyond merely retrieving a relevant statement. We also test an LCS-only baseline in Appendix~\ref{app:additional-results}, confirming that the gains do not come from simply packaging LCS for retrieval.

\textbf{Impact of CWA layer retrieval.} Removing CWA layer retrieval causes the largest performance drop of CWAGraph, from 79.6 to 29.1 Task-Macro Score. It shows that the CWA layer is the main resolution path of CWAGraph for SetQA task rather than auxiliary metadata. We also test CWAGraph's performance on general QA in Appendix~\ref{app:hotpotqa-pilot}. Results indicate that CWA layer does not degrade the performance on general QA, compared to Naive RAG and LightRAG.

\subsection{Oracle Analysis (RQ4)}
\label{sec:rq4}

\begin{wrapfigure}[11]{r}{0.43\textwidth}
\vspace{-12pt}
\centering
\includegraphics[width=\linewidth]{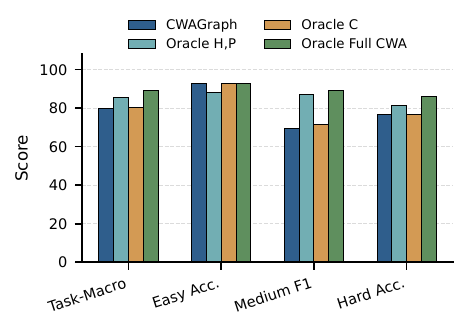}
\vspace{-22pt}
\caption{Oracle analysis on Technical Manuals.}
\label{fig:oracle}
\vspace{-10pt}
\end{wrapfigure}

To estimate the remaining headroom in automatic CWA layer construction, we conduct an oracle analysis on Technical Manuals. 
Specifically, we replace the extracted hierarchy-peer structure, the extracted complement records, or both of them with human verified data (denoted as Oracle $H,P$, Oracle $C$, and Oracle Full CWA, respectively), while keeping the same retrieval and answer pipeline in CWAGraph. Figure \ref{fig:oracle} displays the performance of these oracles, along with CWAGraph's performance (from Table \ref{tab:main-results}).
Concrete oracle scores, including those on Food Safety Regulations, are reported in Appendix~\ref{app:technical-analysis-tables} and Appendix~\ref{app:food-oracle}.

\textbf{Hierarchy-peer construction errors.} Oracle $H,P$ improves CWAGraph's Medium-level F1 from 69.4 to 87.3, showing that scope recovery remains a major source of error.

\textbf{Complement construction errors.} Oracle $C$ provides a smaller gain, moving Task-Macro Score from 79.6 to 80.3, and Medium-level F1 from 69.4 to 71.5. It suggests that complement extraction and boundary normalization are not the only remaining bottleneck on Technical Manuals.

\textbf{Full oracle CWA layer.} Oracle Full CWA raises Task-Macro Score from 79.6 to 89.3. Since the answer pipeline and backbone LLM are unchanged in this analysis, the remaining errors involve retrieval and answer generation rather than CWA layer construction.

\section{Limitations and Future Work}
\label{app:limitations}

\paragraph{Scope of completeness reasoning.}
The LCS frame in this paper covers single-statement local completeness. We do not handle distributed completeness, where closure is jointly determined by multiple statements, nor corpus-level closure, where the absence of any mention across the entire corpus is treated as evidence against a fact. Extending the resolution algorithm to handle either case is left to future work.

\paragraph{Domain coverage.}
We evaluate on two source domains, Technical Manuals and Food Safety Regulations. The prevalence study in Appendix~\ref{app:lcs-prevalence} also shows that LCS-style wording appears in an external tariff corpus. All benchmark documents are in English.

\paragraph{Public benchmark scale.}
LCS-rich corpora at scale are often proprietary, paywalled, or require domain-expert annotation, such as legal contracts, medical guidelines, and internal compliance standards. This constrains publicly releasable QA construction at this stage. SetQA is a feasible open evaluation under these constraints; scaling it further will require institutional access or expert annotators beyond this work's scope.

\paragraph{Offline cost.}
CWAGraph offline construction is more expensive than pure chunk-based RAG and some graph-based RAG, mainly because it adds complement parsing and hierarchy-peer scope resolution on top of standard graph extraction. Reducing this overhead, for example through batched resolution or a smaller specialized extractor, is left to future work.

\section{Conclusion}
\label{sec:conclu}
\vspace{-0.2cm}
In this paper, we introduced CWAGraph, a novel graph-based RAG framework for LCSs that standard OWA graphs cannot resolve. By introducing Hierarchy, Peer and Complement, our CWAGraph resolves each LCS's operative scope, making it addressable from in-scope entities, and then retrieving it through an entity-anchored CWA path. Our experiments on specially constructed SetQA demonstrate CWAGraph's consistent performance gains over chunk-based, long-context, and graph-based RAG baselines.

\begin{ack}
This work received no third-party funding. The authors declare no competing interests.
\end{ack}

\bibliographystyle{plainnat}
\bibliography{references}

@article{lewis2020retrieval,
  title={Retrieval-augmented generation for knowledge-intensive nlp tasks},
  author={Lewis, Patrick and Perez, Ethan and Piktus, Aleksandra and Petroni, Fabio and Karpukhin, Vladimir and Goyal, Naman and K{\"u}ttler, Heinrich and Lewis, Mike and Yih, Wen-tau and Rockt{\"a}schel, Tim and others},
  journal={Advances in neural information processing systems},
  volume={33},
  pages={9459--9474},
  year={2020}
}

@article{gao2023retrieval,
  title={Retrieval-augmented generation for large language models: A survey},
  author={Gao, Yunfan and Xiong, Yun and Gao, Xinyu and Jia, Kangxiang and Pan, Jinliu and Bi, Yuxi and Dai, Yixin and Sun, Jiawei and Wang, Haofen and Wang, Haofen and others},
  journal={arXiv preprint arXiv:2312.10997},
  volume={2},
  number={1},
  pages={32},
  year={2023}
}

@inproceedings{karpukhin2020dense,
  title={Dense passage retrieval for open-domain question answering},
  author={Karpukhin, Vladimir and Oguz, Barlas and Min, Sewon and Lewis, Patrick and Wu, Ledell and Edunov, Sergey and Chen, Danqi and Yih, Wen-tau},
  booktitle={Proceedings of the 2020 conference on empirical methods in natural language processing (EMNLP)},
  pages={6769--6781},
  year={2020}
}

@inproceedings{castelli2020techqa,
  title={The techqa dataset},
  author={Castelli, Vittorio and Chakravarti, Rishav and Dana, Saswati and Ferritto, Anthony and Florian, Radu and Franz, Martin and Garg, Dinesh and Khandelwal, Dinesh and McCarley, J Scott and McCawley, Michael and others},
  booktitle={Proceedings of the 58th annual meeting of the association for computational linguistics},
  pages={1269--1278},
  year={2020}
}

@article{hendrycks2021cuad,
  title={Cuad: An expert-annotated nlp dataset for legal contract review},
  author={Hendrycks, Dan and Burns, Collin and Chen, Anya and Ball, Spencer},
  journal={arXiv preprint arXiv:2103.06268},
  year={2021}
}

@article{edge2024graphrag,
  title={From local to global: A graph rag approach to query-focused summarization},
  author={Edge, Darren and Trinh, Ha and Cheng, Newman and Bradley, Joshua and Chao, Alex and Mody, Apurva and Truitt, Steven and Metropolitansky, Dasha and Ness, Robert Osazuwa and Larson, Jonathan},
  journal={arXiv preprint arXiv:2404.16130},
  year={2024}
}

@article{guo2024lightrag,
  title={Lightrag: Simple and fast retrieval-augmented generation},
  author={Guo, Zirui and Xia, Lianghao and Yu, Yanhua and Ao, Tian and Huang, Chao},
  journal={arXiv preprint arXiv:2410.05779},
  volume={2},
  number={3},
  year={2024}
}

@article{gutierrez2024hipporag,
  title={Hipporag: Neurobiologically inspired long-term memory for large language models},
  author={Guti{\'e}rrez, Bernal J and Shu, Yiheng and Gu, Yu and Yasunaga, Michihiro and Su, Yu},
  journal={Advances in neural information processing systems},
  volume={37},
  pages={59532--59569},
  year={2024}
}

@inproceedings{liu2025hoprag,
  title={Hoprag: Multi-hop reasoning for logic-aware retrieval-augmented generation},
  author={Liu, Hao and Wang, Zhengren and Chen, Xi and Li, Zhiyu and Xiong, Feiyu and Yu, Qinhan and Zhang, Wentao},
  booktitle={Findings of the Association for Computational Linguistics: ACL 2025},
  pages={1897--1913},
  year={2025}
}

@article{luo2025hypergraphrag,
  title={Hypergraphrag: Retrieval-augmented generation via hypergraph-structured knowledge representation},
  author={Luo, Haoran and Chen, Guanting and Zheng, Yandan and Wu, Xiaobao and Guo, Yikai and Lin, Qika and Feng, Yu and Kuang, Zemin and Song, Meina and Zhu, Yifan and others},
  journal={arXiv preprint arXiv:2503.21322},
  year={2025}
}

@inproceedings{yao2023react,
  title = {{ReAct}: Synergizing Reasoning and Acting in Language Models},
  author = {Yao, Shunyu and Zhao, Jeffrey and Yu, Dian and Du, Nan and Shafran, Izhak and Narasimhan, Karthik and Cao, Yuan},
  booktitle = {International Conference on Learning Representations (ICLR) },
  year = {2023},
  html = {https://arxiv.org/abs/2210.03629},
}

@misc{xu2024retrieval,
      title={Retrieval meets Long Context Large Language Models}, 
      author={Peng Xu and Wei Ping and Xianchao Wu and Lawrence McAfee and Chen Zhu and Zihan Liu and Sandeep Subramanian and Evelina Bakhturina and Mohammad Shoeybi and Bryan Catanzaro},
      year={2024},
      eprint={2310.03025},
      archivePrefix={arXiv},
      primaryClass={cs.CL},
      url={https://arxiv.org/abs/2310.03025}, 
}

@article{zheng2023judging,
  title={Judging llm-as-a-judge with mt-bench and chatbot arena},
  author={Zheng, Lianmin and Chiang, Wei-Lin and Sheng, Ying and Zhuang, Siyuan and Wu, Zhanghao and Zhuang, Yonghao and Lin, Zi and Li, Zhuohan and Li, Dacheng and Xing, Eric and others},
  journal={Advances in neural information processing systems},
  volume={36},
  pages={46595--46623},
  year={2023}
}

@incollection{reiter1978closed,
  title={On closed world data bases},
  author={Reiter, Raymond},
  booktitle={Readings in artificial intelligence},
  pages={119--140},
  year={1981},
  publisher={Elsevier}
}

@article{etzioni1997closed,
  title={Sound and efficient closed-world reasoning for planning},
  author={Etzioni, Oren and Golden, Keith and Weld, Daniel S},
  journal={Artificial Intelligence},
  volume={89},
  number={1-2},
  pages={113--148},
  year={1997},
  publisher={Elsevier}
}

@inproceedings{galarraga2013amie,
  title={AMIE: association rule mining under incomplete evidence in ontological knowledge bases},
  author={Gal{\'a}rraga, Luis Antonio and Teflioudi, Christina and Hose, Katja and Suchanek, Fabian},
  booktitle={Proceedings of the 22nd international conference on World Wide Web},
  pages={413--422},
  year={2013}
}

@inproceedings{krompass2015type,
  title={Type-constrained representation learning in knowledge graphs},
  author={Krompa{\ss}, Denis and Baier, Stephan and Tresp, Volker},
  booktitle={International semantic web conference},
  pages={640--655},
  year={2015},
  organization={Springer}
}

@article{amouyal2023qampari,
  title={Qampari: An open-domain question answering benchmark for questions with many answers from multiple paragraphs},
  author={Amouyal, Samuel Joseph and Wolfson, Tomer and Rubin, Ohad and Yoran, Ori and Herzig, Jonathan and Berant, Jonathan},
  journal={arXiv preprint arXiv:2205.12665},
  year={2022}
}

@misc{clark2018arc,
      title={Think you have Solved Question Answering? Try ARC, the AI2 Reasoning Challenge}, 
      author={Peter Clark and Isaac Cowhey and Oren Etzioni and Tushar Khot and Ashish Sabharwal and Carissa Schoenick and Oyvind Tafjord},
      year={2018},
      eprint={1803.05457},
      archivePrefix={arXiv},
      primaryClass={cs.AI},
      url={https://arxiv.org/abs/1803.05457}, 
}

@inproceedings{darari2013completeness,
  title={Completeness statements about RDF data sources and their use for query answering},
  author={Darari, Fariz and Nutt, Werner and Pirro, Giuseppe and Razniewski, Simon},
  booktitle={International Semantic Web Conference},
  pages={66--83},
  year={2013},
  organization={Springer}
}

@article{razniewski2024survey,
  title={Completeness, recall, and negation in open-world knowledge bases: A survey},
  author={Razniewski, Simon and Arnaout, Hiba and Ghosh, Shrestha and Suchanek, Fabian},
  journal={ACM Computing Surveys},
  volume={56},
  number={6},
  pages={1--42},
  year={2024},
  publisher={ACM New York, NY}
}

@article{zhou2006learning,
  title={Learning with hypergraphs: Clustering, classification, and embedding},
  author={Zhou, Dengyong and Huang, Jiayuan and Sch{\"o}lkopf, Bernhard},
  journal={Advances in neural information processing systems},
  volume={19},
  year={2006}
}

@article{wen2016representation,
  title={On the representation and embedding of knowledge bases beyond binary relations},
  author={Wen, Jianfeng and Li, Jianxin and Mao, Yongyi and Chen, Shini and Zhang, Richong},
  journal={arXiv preprint arXiv:1604.08642},
  year={2016}
}

@inproceedings{rosso2020beyond,
  title={Beyond triplets: hyper-relational knowledge graph embedding for link prediction},
  author={Rosso, Paolo and Yang, Dingqi and Cudr{\'e}-Mauroux, Philippe},
  booktitle={Proceedings of the web conference 2020},
  pages={1885--1896},
  year={2020}
}

@inproceedings{galkin2020message,
  title={Message passing for hyper-relational knowledge graphs},
  author={Galkin, Mikhail and Trivedi, Priyansh and Maheshwari, Gaurav and Usbeck, Ricardo and Lehmann, Jens},
  booktitle={Proceedings of the 2020 conference on empirical methods in natural language processing (EMNLP)},
  pages={7346--7359},
  year={2020}
}

@article{robertson2009probabilistic,
author = {Robertson, Stephen and Zaragoza, Hugo},
title = {The Probabilistic Relevance Framework: BM25 and Beyond},
year = {2009},
issue_date = {April 2009},
publisher = {Now Publishers Inc.},
address = {Hanover, MA, USA},
volume = {3},
number = {4},
issn = {1554-0669},
url = {https://doi.org/10.1561/1500000019},
doi = {10.1561/1500000019},
journal = {Found. Trends Inf. Retr.},
month = apr,
pages = {333–389},
numpages = {57}
}

@inproceedings{cormack2009reciprocal,
  title={Reciprocal rank fusion outperforms condorcet and individual rank learning methods},
  author={Cormack, Gordon V and Clarke, Charles LA and Buettcher, Stefan},
  booktitle={Proceedings of the 32nd international ACM SIGIR conference on Research and development in information retrieval},
  pages={758--759},
  year={2009}
}

@article{bordes2013translating,
  title={Translating embeddings for modeling multi-relational data},
  author={Bordes, Antoine and Usunier, Nicolas and Garcia-Duran, Alberto and Weston, Jason and Yakhnenko, Oksana},
  journal={Advances in neural information processing systems},
  volume={26},
  year={2013}
}

@article{nickel2016review,
  title={A review of relational machine learning for knowledge graphs},
  author={Nickel, Maximilian and Murphy, Kevin and Tresp, Volker and Gabrilovich, Evgeniy},
  journal={Proceedings of the IEEE},
  volume={104},
  number={1},
  pages={11--33},
  year={2015},
  publisher={IEEE}
}

@inproceedings{chen2025pathrag,
  title={Pathrag: Pruning graph-based retrieval augmented generation with relational paths},
  author={Chen, Boyu and Guo, Zirui and Yang, Zidan and Chen, Yuluo and Chen, Junze and Liu, Zhenghao and Shi, Chuan and Yang, Cheng},
  booktitle={Proceedings of the AAAI conference on artificial intelligence},
  volume={40},
  number={36},
  pages={30183--30191},
  year={2026}
}

@inproceedings{liang2024kag,
  title={Kag: Boosting llms in professional domains via knowledge augmented generation},
  author={Liang, Lei and Bo, Zhongpu and Gui, Zhengke and Zhu, Zhongshu and Zhong, Ling and Zhao, Peilong and Sun, Mengshu and Zhang, Zhiqiang and Zhou, Jun and Chen, Wenguang and others},
  booktitle={Companion Proceedings of the ACM on Web Conference 2025},
  pages={334--343},
  year={2025}
}

@article{wang2025pikerag,
  title={Pike-rag: specialized knowledge and rationale augmented generation},
  author={Wang, Jinyu and Fu, Jingjing and Wang, Rui and Song, Lei and Bian, Jiang},
  journal={arXiv preprint arXiv:2501.11551},
  year={2025}
}

@inproceedings{hou2025heterogeneous,
  title={Heterogeneous influence maximization in user recommendation},
  author={Hou, Hongru and Sun, Jiachen and Lin, Wenqing and Bi, Wendong and Wang, Xiangrong and Yang, Deqing},
  booktitle={Proceedings of the 34th ACM International Conference on Information and Knowledge Management},
  pages={5747--5754},
  year={2025}
}

@article{hou2026prorl,
  title={ProRL: Effective Reinforcement Learning for Proactive Recommendation via Rectified Policy Gradient Estimation},
  author={Hou, Hongru and Mei, Tiehua and Geng, Denghui and Huang, Jinhui and Xu, Ao and Chen, Hengrui and Liang, Jiaqing and Yang, Deqing},
  journal={arXiv preprint arXiv:2605.28293},
  year={2026}
}

@inproceedings{mei2026good,
  title={Good reasoning makes good demonstrations: Implicit reasoning quality supervision via in-context reinforcement learning},
  author={Mei, Tiehua and Lv, Minxuan and Pan, Leiyu and Su, Zhenpeng and Hou, Hongru and Chen, Hengrui and Xu, Ao and Yang, Deqing},
  booktitle={Findings of the Association for Computational Linguistics: ACL 2026},
  pages={30452--30469},
  year={2026}
}

@inproceedings{yang2018hotpotqa,
  title={HotpotQA: A dataset for diverse, explainable multi-hop question answering},
  author={Yang, Zhilin and Qi, Peng and Zhang, Saizheng and Bengio, Yoshua and Cohen, William and Salakhutdinov, Ruslan and Manning, Christopher D},
  booktitle={Proceedings of the 2018 conference on empirical methods in natural language processing},
  pages={2369--2380},
  year={2018}
}

@inproceedings{ho2020constructing,
  title={Constructing a multi-hop qa dataset for comprehensive evaluation of reasoning steps},
  author={Ho, Xanh and Nguyen, Anh-Khoa Duong and Sugawara, Saku and Aizawa, Akiko},
  booktitle={Proceedings of the 28th International Conference on Computational Linguistics},
  pages={6609--6625},
  year={2020}
}

@article{mei2026deepresearch,
  title   = {Deep Research as Rubric for Reinforcement Learning},
  author  = {Mei, Wangyi and Gu, Zhouhong and Bai, Zhenhan
             and Cai, Yin and Zhang, Lefan and Ding, Zhenxin
             and Chen, Bo and Gao, Yan and Wu, Yi and Hu, Yao
             and Liang, Jiaqing and Yang, Deqing},
  journal = {arXiv preprint arXiv:2606.01091},
  year    = {2026},
  doi     = {10.48550/arXiv.2606.01091},
  url     = {https://arxiv.org/abs/2606.01091}
}

@article{10.1145/3837131,
author = {Xu, Ganlin and Zhang, Linghao and Yin, Zhitao and Xi, Hongda and Yang, Chen and Liang, Jiaqing and Lu, Weijia and Jiang, Sihang and Xiao, Yanghua and Yang, Deqing},
title = {When RAG Meets Query Planning: Logical Query Trees for Exploratory Reasoning Problems},
year = {2026},
issue_date = {September 2026},
publisher = {Association for Computing Machinery},
address = {New York, NY, USA},
volume = {4},
number = {4},
url = {https://doi.org/10.1145/3837131},
doi = {10.1145/3837131},
journal = {Proc. ACM Manag. Data},
month = sep,
articleno = {293},
numpages = {27}
}

@inproceedings{xu-etal-2025-logical,
    title = "Logical Consistency is Vital: Neural-Symbolic Information Retrieval for Negative-Constraint Queries",
    author = "Xu, Ganlin  and
      Zhang, Zhoujia  and
      Mei, Wangyi  and
      Liang, Jiaqing  and
      Lu, Weijia  and
      Zhang, Xiaodong  and
      Yang, Zhifei  and
      Ma, Xiaofeng  and
      Xiao, Yanghua  and
      Yang, Deqing",
    editor = "Che, Wanxiang  and
      Nabende, Joyce  and
      Shutova, Ekaterina  and
      Pilehvar, Mohammad Taher",
    booktitle = "Findings of the {A}ssociation for {C}omputational {L}inguistics: {ACL} 2025",
    month = jul,
    year = "2025",
    address = "Vienna, Austria",
    publisher = "Association for Computational Linguistics",
    url = "https://aclanthology.org/2025.findings-acl.92/",
    doi = "10.18653/v1/2025.findings-acl.92",
    pages = "1828--1847",
    ISBN = "979-8-89176-256-5"
}

\clearpage
\appendix

\section{SetQA Construction}
\label{app:setqa-construction}

SetQA is built from two source corpora: Huawei S-series network switch manuals (\emph{Technical Manuals}) and GB 2760, China's national food additive standard (\emph{Food Safety Regulations}). The LLM is used only to collect candidate LCS segments. Multiple expert annotators determine the final statement, universe scope, predicate, boundary, and QA labels. During construction, annotators do not see any CWAGraph or baseline output. All gold answers are fixed before any method is evaluated.

\subsection{Pipeline}

\paragraph{Statement extraction.}
An LLM reads each chunk and returns candidate text segments that may express an LCS. We use a high-recall prompt: any segment with closed-scope wording, such as ``all'', ``only'', ``the following'', ``except'', or ``otherwise'', is kept in its original form without rewriting or labeling.

\paragraph{Scope reconciliation.}
For each retained statement, multiple expert annotators independently build the universe scope from the corpus, then reconcile their drafts in two rounds before the scope is fixed.

\paragraph{Question instantiation.}
From each statement and its reconciled scope, we make three question levels. \textbf{Easy-level} questions pick an in-scope entity that is not explicitly mentioned in the source statement and ask whether the predicate applies to it. \textbf{Medium-level} questions ask which in-scope entities the predicate holds for. \textbf{Hard-level} questions ask how many in-scope entities the predicate holds for~\citep{xu-etal-2025-logical}.

\paragraph{Human verification.}
Multiple annotators check each step independently. We keep consensus items and remove cases that remain ambiguous after review. For each question, both annotators verify that the wording matches the scope, that the gold answer follows from the statement and the reconciled scope, and that the question cannot be solved by simple word overlap. Annotators never see any CWAGraph or baseline output during construction.

After construction, the human-verified LCS pool for Technical Manuals contains 146 statements. Before question instantiation, we filter this pool by ground-truth availability (the complete answer set must be recoverable from the corpus), semantic deduplication, and entity diversity. In total, SetQA contains 493 QA pairs that reference 223 distinct verified LCSs.

\subsection{Candidate Statement Extraction Prompt}
\label{app:lcs-candidate-prompt}

This prompt is used only to collect candidate LCS segments. It does not determine the final scope, predicate, boundary, or answer labels. These are fixed during human verification.

\begin{promptbox}{Candidate Statement Extraction Prompt}
\textbf{Role.}\quad You are an extraction assistant for closed-corpus QA benchmark construction.

\medskip
\textbf{Task.}\quad Extract candidate local completeness statements from the document chunk.

\medskip
\textbf{Definition.}\quad A local completeness statement states a local scope and a boundary for whether a rule, property, permission, support relation, or prohibition applies. The statement may be one sentence, one bullet, or a short contiguous passage. If several adjacent sentences jointly define the same boundary, return the whole passage as one \texttt{raw\_text} segment.

\medskip
\textbf{Keep segments with:}
\begin{itemize}
    \item closed-scope wording such as ``only'', ``all'', ``every'', ``the following'', or a complete list;
    \item boundary wording such as ``other'', ``remaining'', ``otherwise'', ``all other'', ``except'', or ``except for'';
    \item condition-complete applicability, such as ``only when ...'', ``if and only if ...'', or ``no ... unless ...'';
    \item nearby positive and negative cases when they jointly define one local boundary.
\end{itemize}

\textbf{Skip:}
\begin{itemize}
    \item command definitions or feature definitions;
    \item default states;
    \item headings, parameter lists, or view/syntax lists;
    \item lifecycle, failure, or operational side-effect lists unless they define whether the queried rule or property itself applies;
    \item general requirements that do not close a local scope.
\end{itemize}

\textbf{Instructions.}
\begin{itemize}
    \item Extract only original contiguous text segments from the chunk.
    \item Do not rewrite, normalize, infer, or explain.
    \item Prefer high recall: borderline candidates are acceptable because humans will verify them later.
    \item Output JSON only.
\end{itemize}

\textbf{Input.}
\par\smallskip
{\ttfamily
<document\_chunk>\\
\{chunk\}\\
</document\_chunk>
}

\medskip
\textbf{Output format.}
\par\smallskip
{\ttfamily
[\\
\hspace*{1em}\{"raw\_text": "..."\}\\
]
}
\end{promptbox}

\subsection{Example}

A schematic example is shown below.
\begin{itemize}
    \item \textbf{Statement:} \emph{``All noble gases are chemically inert under standard conditions, except xenon.''}
    \item \textbf{Reconciled scope:} \{helium, neon, argon, krypton, xenon, radon\}
    \item \textbf{Easy question:} \emph{Is argon chemically inert under standard conditions?} (gold: yes)
    \item \textbf{Medium question:} \emph{Which noble gases are chemically inert under standard conditions?} (gold: \{helium, neon, argon, krypton, radon\})
    \item \textbf{Hard question:} \emph{How many noble gases are chemically inert under standard conditions?} (gold: 5)
\end{itemize}
Actual SetQA items follow the same procedure on the two source corpora.

\subsection{LCS Prevalence in Source Corpora}
\label{app:lcs-prevalence}

To characterize how often LCS-style statements appear in source material, we count local contexts that contain at least one candidate boundary or closed-scope expression. The evaluated corpora use the same benchmark source chunks as SetQA. We also include China tariff rules as a supplementary external corpus, segmented into text windows, to check whether similar patterns appear outside the two SetQA domains.

\begin{table}[h]
\centering
\caption{LCS candidate prevalence in the evaluated source corpora and external reference domains.}
\label{tab:lcs-prevalence}
\small
\begin{tabular}{@{}p{0.15\textwidth}p{0.24\textwidth}p{0.18\textwidth}rrr@{}}
\toprule
Domain & Source & Chunk unit & Chunks & Cand. & \% \\
\midrule
Technical manuals & Huawei S-series manuals & Benchmark chunk & 1003 & 621 & 61.91 \\
Food regulations & GB 2760 standard & Benchmark chunk & 372 & 146 & 39.25 \\
Tariff rules & China tariff rules & 3000-char fixed & 563 & 330 & 58.61 \\
\bottomrule
\end{tabular}
\end{table}

LCS candidates appear in a substantial fraction of both evaluated corpora and in the external tariff reference domain. This supports treating LCS resolution as a recurring corpus phenomenon rather than a pattern specific to the two SetQA domains.

\section{Proofs}
\label{app:proofs}

\subsection{Proof of Proposition~\ref{prop:deficit}}
\label{app:proof-prop1}

We restate Proposition~\ref{prop:deficit} for convenience.

\begin{quote}
\textbf{Proposition 1.}
\emph{Let $\mathcal{N}_k(e;\mathcal{G})$ be the $k$-hop neighborhood of an entity $e$ in an OWA graph $\mathcal{G}$. For any finite $k$, $\sigma$ cannot be resolved for $R_\sigma$ from $\mathcal{N}_k(e;\mathcal{G})$ alone.}
\end{quote}

\begin{proof}
This proof concerns the representation limit of an OWA graph, not the quality of the extractor. We allow the graph to contain all positive source-supported facts that help the query entity, including universe membership and all explicitly named boundary members. The only information not available in an OWA graph is a closure certificate stating that the named boundary side is complete.

Consider an in-scope entity $e \in U_\sigma$ whose membership in $R_\sigma$ is not explicitly stored in $\mathcal{G}$. Even with all positive source-supported facts available, the extracted graph has no closure certificate that fixes whether $e$ belongs to $B_\sigma$ or to $R_\sigma$.

Under OWA, a missing edge is unknown rather than false. Therefore, the same $\mathcal{N}_k(e;\mathcal{G})$ is consistent with two completions: one where $e \in B_\sigma$, and one where $e \in R_\sigma$. Since both completions agree with all positive edges stored in $\mathcal{G}$, no procedure operating only on $\mathcal{N}_k(e;\mathcal{G})$ can distinguish them. Hence $\sigma$ cannot be resolved for such entities from finite $k$-hop OWA retrieval alone.
\end{proof}

\paragraph{Remark.}
Standard KG extraction outputs only facts stated explicitly in the source. Every output triple must trace back to a specific text segment, so anything requiring rule-based implication is left to downstream reasoning rather than handled at extraction time. This holds for both LLM-based and rule-based pipelines - any implied triple, including those an LCS would induce, is not produced during extraction.

\subsection{Proof of Proposition~\ref{prop:minimal-decomposition}}
\label{app:proof-prop2}

We restate Proposition~\ref{prop:minimal-decomposition} for convenience.

\begin{quote}
\textbf{Proposition 2.}
\emph{Under the representation setting in Definition~\ref{def:cwagraph}, hierarchy and complement are each necessary for resolving local completeness statements.}
\end{quote}

\begin{proof}
We show necessity by removing each component and constructing, in each case, two worlds that are consistent with the same represented structure yet yield different LCS resolutions.

Without \textbf{Hierarchy}, complement records may state a predicate-bearing boundary, but the representation has no vertical membership relation that determines whether a concrete entity belongs to the universe scope. Consider an entity $e$ and a scope class $U_\sigma$. In one world, $e$ is a member of $U_\sigma$ and belongs to $R_\sigma$; in another world, $e$ is outside $U_\sigma$ entirely. Without hierarchy, no vertical membership edge connects $e$ to $U_\sigma$, so both worlds produce the same represented structure. Since the induced split differs, the LCS cannot be resolved.

Without \textbf{Complement}, the represented structure contains only entity organization. Hierarchy can state vertical membership, but it records neither the predicate nor the local completeness declaration for this statement. For any unnamed entity $e$ in the ground-truth $U_\sigma \setminus B_\sigma$, neither positive nor negative predicate status is stored in the representation. By the same indistinguishability argument as Proposition~\ref{prop:deficit}, the LCS cannot be resolved.
\end{proof}

\section{Algorithm}
\label{app:method-pseudocode}

This appendix provides the step-by-step pseudocode referenced in Section~\ref{sec:method}. We separate offline construction from online retrieval.

\subsection{Symbol and Operator Definitions}
\label{app:operator-definitions}

The symbols and auxiliary operators used in Algorithms~1 and~2 are defined below. They correspond to steps that the main text names at a high level but does not expand line by line.

\paragraph{Grounding.}
For a textual reference $x$ in a complement record, $\textsc{Ground}_{H}(x)$ returns the hierarchy nodes that $x$ refers to:
\[
\textsc{Ground}_{H}(x)=\mathrm{Resolve}(\mathrm{Cand}_{H}(x), x),
\]
where $\mathrm{Cand}_{H}(x)$ collects hierarchy nodes whose name or aliases match the normalized $x$. A singleton candidate is returned directly; otherwise the grounding-disambiguation prompt in Appendix~\ref{app:prompt-grounding} selects those that are aliases or co-references of $x$. If no candidate matches, the complement record is dropped.

\paragraph{Peer-guided pruning.}
$\Gamma_P(\widehat U;H)$ returns a local hierarchy $H'$ used to resolve a single LCS:
\[
H' = H \setminus \Delta_P(\widehat U;H),
\]
where $\Delta_P(\widehat U;H)$ collects hierarchy edges inside $\mathrm{Desc}_{H}^{*}(\widehat U)$ under which two peer-linked entities attach to the same universe at incompatible depths.

\paragraph{Fuzzy entity matching.}
At retrieval time, $\textsc{FuzzyMatch}(V_q,E)$ maps query strings $V_q$ to entity identifiers in $E$ using the normalization and alias rules from $\textsc{Ground}$, with a fallback to lexical and embedding similarity over entity names and descriptions. Strings with no match are dropped from the entity-anchored path but can still match evidence through the semantic path.

\paragraph{RRF with entity-anchor bonus.}
Standard reciprocal-rank fusion is
\[
\mathrm{RRF}(x)=\sum_{s\in S(x)} \frac{1}{k_0+\mathrm{rank}_{s}(x)},
\]
with $S(x)$ the retrieval signals returning $x$ and $k_0$ the smoothing constant. For complement records we add an entity-anchor indicator:
\[
\mathrm{RRF}^{+}(x)=\mathrm{RRF}(x)+\lambda\cdot \mathbf{1}[x\in C_{\mathrm{ent}}^{*}(q)],
\]
where $C_{\mathrm{ent}}^{*}(q)$ are complements reached through the entity-addressing index $A_{C\leftrightarrow E}$. Entities and OWA triples are scored by plain $\mathrm{RRF}$.

\subsection{CWAGraph Construction}
\label{app:alg-construction}

\begin{algorithm}[H]
\caption{CWAGraph Construction}
\begin{algorithmic}[1]
\REQUIRE Corpus $\mathcal{K}$, extraction model $\mathcal{M}_{\text{ext}}$
\ENSURE CWAGraph $\mathcal{G}_{\text{CWA}} = (E, R, H, P, C^*)$, entity-addressing index $A_{C\leftrightarrow E}$
\STATE $E, R, H_{\text{raw}}, P_{\text{raw}}, C_{\text{raw}}, C^*, A_{C\leftrightarrow E} \gets \emptyset$
\FOR{each chunk $d \in \mathcal{K}$}
\STATE $(E_d, R_d, H_d, P_d, C_d^{\mathrm{raw}}) \gets \mathcal{M}_{\text{ext}}(d)$
\STATE $E \mathrel{\cup}= E_d$;\; $R \mathrel{\cup}= R_d$;\; $H_{\text{raw}} \mathrel{\cup}= H_d$;\; $P_{\text{raw}} \mathrel{\cup}= P_d$;\; $C_{\text{raw}} \mathrel{\cup}= C_d^{\mathrm{raw}}$
\ENDFOR
\STATE $H \gets H_{\text{raw}}$;\; $P \gets P_{\text{raw}}$
\FOR{each retained $c = (u_{\text{all}}, b^{\mathrm{ref}}, \phi_c, s_c) \in C_{\text{raw}}$}
\STATE $\widehat U_{\text{all}} \gets \textsc{Ground}_{H}(u_{\text{all}})$;\; $H' \gets \Gamma_P(\widehat U_{\text{all}};H)$
\STATE $U_{\text{all}} \gets \textsc{Desc}_{H'}^{*}(\widehat U_{\text{all}})$
\STATE $\widehat B_c \gets \textsc{Ground}_{H'}(b^{\mathrm{ref}})$
\STATE $B_c \gets \textsc{Desc}_{H'}^{*}(\widehat B_c)\cap U_{\text{all}}$;\; $R_c \gets U_{\text{all}}\setminus B_c$
\STATE $c^{*} \gets (U_{\text{all}},B_c,R_c,\phi_c,s_c)$
\STATE $C^* \mathrel{\cup}= \{c^{*}\}$
\FOR{each $e \in U_{\text{all}}$}
\STATE $A_{C\leftrightarrow E} \mathrel{\cup}= \{(c^{*},e)\}$
\ENDFOR
\ENDFOR
\end{algorithmic}
\end{algorithm}

\subsection{CWAGraph Retrieval Strategy}
\label{app:alg-retrieval}

\begin{algorithm}[H]
\caption{CWAGraph Retrieval Strategy}
\begin{algorithmic}[1]
\REQUIRE Query $q$, CWAGraph $\mathcal{G}_{\text{CWA}}$, entity-addressing index $A_{C\leftrightarrow E}$
\ENSURE Ranked evidence $\mathcal{R}(q)$, family context $\mathrm{Fam}_{H,P}(q)$
\STATE $V_q \gets \textsc{ParseEntities}(q)$;\; $\widetilde E_q \gets \textsc{FuzzyMatch}(V_q, E)$
\STATE $C_{\mathrm{ent}}^{*}(q) \gets \{\,c \in C^* \mid \exists e \in \widetilde E_q : (c,e)\in A_{C\leftrightarrow E}\,\}$
\STATE $\mathrm{Fam}_{H,P}(q) \gets \textsc{FamilyContext}(\widetilde E_q, C_{\mathrm{ent}}^{*}(q), H, P)$
\STATE $C_{\mathrm{sem}}^{*}(q) \gets \textsc{TopKComplement}(q,C^*)$;\; $E_{\mathrm{sem}}(q) \gets \textsc{TopKEntity}_{\mathrm{CWA}}(q)$
\STATE $P_{\mathrm{com}}(q) \gets \{\,\tau(c)\mid c\in C_{\mathrm{ent}}^{*}(q)\cup C_{\mathrm{sem}}^{*}(q)\,\}$
\STATE $P_{\mathrm{ent}}(q) \gets \widetilde E_q \cup E_{\mathrm{sem}}(q)$
\STATE $E_{\mathrm{OWA}}(q), R_{\mathrm{OWA}}(q) \gets \textsc{RetrieveOWA}(q,\widetilde E_q,E,R)$
\STATE $P_{\mathrm{ent}}(q) \gets P_{\mathrm{ent}}(q)\cup E_{\mathrm{OWA}}(q)$;\; $P_{\mathrm{rel}}(q) \gets R_{\mathrm{OWA}}(q)$
\STATE $\mathcal{R}(q) \gets \textsc{Merge}\{\mathrm{RRF}^{+}(P_{\mathrm{com}}(q)),\mathrm{RRF}(P_{\mathrm{ent}}(q)),\mathrm{RRF}(P_{\mathrm{rel}}(q))\}$
\end{algorithmic}
\end{algorithm}

\FloatBarrier
\section{Experimental Details}
\label{app:exp-details}

\subsection{Baselines}
\label{app:baseline-settings}

The baseline configurations are summarized below. Unless stated otherwise, we keep each baseline's implementation defaults and only set the parameters needed to align each baseline to the same source documents, embedding model, LLM backbone, answer protocol, and context budget~\citep{10.1145/3837131}.

\begin{table}[!htbp]
\centering
\caption{Construction settings and retrieval units.}
\label{tab:baseline-settings}
\scriptsize
\setlength{\tabcolsep}{4pt}
\begin{tabular}{p{0.15\textwidth}p{0.18\textwidth}p{0.48\textwidth}r}
\toprule
Method & Retrieval unit & Construction setting & Budget \\
\midrule
Naive RAG & Dense text chunks & 512 / 64 on Technical Manuals; Food Safety Regulations uses pre-chunked JSONL & 8192 \\
Agentic RAG & Dense chunks + query rewriting & Reuses the Naive RAG index & 8192 \\
Long-Context & Whole documents & No retrieval-time chunking & 32768 \\
LightRAG & KG + text chunks & 1200 / 100; entity gleaning = 1 & 8192 \\
GraphRAG & Local graph search & 1200 / 100; community max cluster size 10; max gleanings 0 & 8192 \\
HopRAG & Graph traversal entries & Implementation defaults unless specified & 8192 \\
HippoRAG & Passage graph retrieval & 1200 / 100 on Technical Manuals; Food uses pre-chunked JSONL; graph type \texttt{facts\_and\_sim\_passage\_node\_unidirectional} & 8192 \\
\textbf{CWAGraph (ours)} & Entity + relation + CWA constraints & 1200 / 100; joint OWA/CWA extraction; hierarchy-peer-complement resolution & 8192 \\
\bottomrule
\end{tabular}
\end{table}

\begin{table}[!htbp]
\centering
\caption{Retrieval settings.}
\label{tab:baseline-retrieval-settings}
\scriptsize
\setlength{\tabcolsep}{4pt}
\begin{tabular}{p{0.16\textwidth}p{0.77\textwidth}}
\toprule
Method & Retrieval setting \\
\midrule
Naive RAG & Cosine top-200 over \texttt{text-embedding-3-large}; greedy budget packing \\
Agentic RAG & Up to 3 turns; LLM decomposes into 1--3 subqueries and checks sufficiency; retrieve top-200 per subquery, deduplicate, greedy pack \\
Long-Context & BM25 over whole documents with \texttt{jieba}; greedy pack by BM25 rank \\
LightRAG & \texttt{mix} mode; \texttt{top\_k=60}; \texttt{chunk\_top\_k=20}; no external reranker; \texttt{only\_need\_context=True} \\
GraphRAG & Local search; community level 2; context budget 8192 \\
HopRAG & \texttt{max\_hop=3}; \texttt{topk=7}; \texttt{initial\_topk=5} \\
HippoRAG & Retrieve top-200; linking top-5; max QA steps 3; no DSPy reranker; greedy pack ranked passages \\
\textbf{CWAGraph (ours)} & Dual-path CWA + OWA retrieval; BM25/cosine/RRF fusion; context budget 8192 \\
\bottomrule
\end{tabular}
\end{table}

All methods use GPT-5.2 for graph construction, traversal, or query processing when the method calls an LLM, and all embedding-based methods use \texttt{text-embedding-3-large}. Final answers are generated by the shared answer-generation script under the same prompt, context budget, sampling temperature 0, and 2048 output-token cap.

For LightRAG and GraphRAG, the Technical Manuals entity types are \{\texttt{model}, \texttt{feature}, \texttt{version}, \texttt{protocol}, \texttt{concept}, \texttt{other}\} and the Food Safety Regulations entity types are \{\texttt{food\_category}, \texttt{additive}, \texttt{concept}, \texttt{other}\}. These type vocabularies adapt the released pipelines to the two domains but do not encode benchmark answers.

For HopRAG, \texttt{initial\_topk} is set to 5 and \texttt{topk} to 7 to keep the traversal pool comparable to the other graph baselines under the same 8192-token context budget. The released/default-style setting uses a much wider entry pool (e.g., top-20); under multi-hop traversal, this expands the candidate nodes before final packing and can expose the reader to far more chunks than the other baselines. We therefore use the recorded init5/top7 setting while keeping the remaining HopRAG logic unchanged.

\FloatBarrier
\subsection{Evaluation Settings}
\label{app:evaluation-settings}

All methods use the answer-generation prompt and the set-matching prompt shown later in this appendix. Sampling temperature is 0 and the output cap is 2048 tokens. Easy-level Accuracy parses the model's yes/no decision; Hard-level Accuracy is exact integer match; Medium-level F1 is computed by the set-matching prompt against the gold set.

Hit@K uses a single LLM-judge prompt for all methods, because GraphRAG, LightRAG, and HippoRAG reorganize source content into summaries that direct string match cannot reliably detect. The judge sees the gold statement and a top-K retrieved unit and decides whether the unit semantically supports the gold statement.

\begin{table}[!htbp]
\centering
\caption{Hit@K matching rules for baseline retrieval analysis.}
\label{tab:hitk-rules}
\small
\setlength{\tabcolsep}{5pt}
\begin{tabular}{p{0.20\linewidth}p{0.70\linewidth}}
\toprule
Method & Hit@K rule \\
\midrule
Naive RAG & LLM-supported semantic match between the gold statement and top-K retrieved chunks. \\
Agentic RAG & LLM-supported semantic match between the gold statement and top-K retrieved chunks after query expansion. \\
Long-Context & Match the gold source chunk to its parent document and check whether a supporting parent document appears in the top-K BM25-ranked documents. \\
LightRAG & LLM-supported semantic match between the gold statement and the retrieved LightRAG context units. \\
GraphRAG & LLM-supported semantic match between the gold statement and ranked local-search source rows, with majority voting on unstable judgments. \\
HopRAG & Use the ranked retrieval output under \texttt{max\_hop=3}, \texttt{topk=7}, and \texttt{initial\_topk=5}. \\
HippoRAG & LLM-supported semantic match between the gold statement and the top-K ranked passages returned by HippoRAG. \\
\bottomrule
\end{tabular}
\end{table}

\subsection{Human Validation of LLM Judge}
\label{app:human-validation-llm-judge}

To verify the reliability of the LLM-based set-matching judge used for Medium-level F1, we randomly sample 200 item-level matching decisions from Medium-level evaluations, 100 from each source domain. Multiple human annotators independently inspect the TP/FP/FN matching decisions and identify LLM-judge errors~\citep{mei2026deepresearch}.

The manual review is run in two rounds. Round 1 covers all 200 item-level decisions and identifies 9 LLM-judge errors (4.50\%). Round 2 also covers all 200 decisions and identifies 11 errors (5.50\%).

The two rounds are highly consistent on the binary error labels: they agree on 198 of 200 decisions (99.00\%), with Cohen's $\kappa$ of 0.895. The observed error rate is about 5\%, supporting the reliability of the Medium-level F1 judge used in the main results.

\FloatBarrier
\section{Additional Results}
\label{app:additional-results}

\subsection{Exact Analysis Tables on Technical Manuals}
\label{app:technical-analysis-tables}

The following tables provide the exact values visualized in the ablation and oracle analysis figures. To isolate whether CWAGraph's gains come from the CWA graph structure or from simply preserving LCS text in a retrievable form, we construct a text-only LCS baseline called \textbf{LCS Only}. This variant stores the same self-contained LCS records extracted during CWA constraint joint extraction and retrieves them via cosine similarity, but does not perform scope resolution, boundary resolution, or entity-addressing indexing. No hierarchy, peer, or resolved complement structure is used.

\begin{table}[!htbp]
\centering
\caption{Exact ablation results on Technical Manuals.}
\label{tab:technical-ablation-exact}
\small
\setlength{\tabcolsep}{7pt}
\begin{tabular}{lcccc}
\toprule
Variant & Task-Macro Score & Easy Acc. & Medium F1 & Hard Acc. \\
\midrule
\textbf{CWAGraph} & 79.6 & 92.6 & 69.4 & 76.9 \\
w/o Peer & 73.0 & 86.1 & 66.8 & 66.2 \\
w/o LCS Resolution & 67.8 & 87.0 & 56.3 & 60.0 \\
LCS Only & 34.2 & 72.2 & 18.1 & 12.3 \\
w/o CWA Retrieval & 29.1 & 46.3 & 13.2 & 27.7 \\
\bottomrule
\end{tabular}
\end{table}

\begin{table}[!htbp]
\centering
\caption{Exact oracle results on Technical Manuals.}
\label{tab:technical-oracle-exact}
\small
\setlength{\tabcolsep}{6pt}
\begin{tabular}{lcccc}
\toprule
Variant & Task-Macro Score & Easy Acc. & Medium F1 & Hard Acc. \\
\midrule
CWAGraph & 79.6 & 92.6 & 69.4 & 76.9 \\
Oracle $H,P$ & 85.6 & 88.0 & 87.3 & 81.5 \\
Oracle $C$ & 80.3 & 92.6 & 71.5 & 76.9 \\
Oracle Full CWA & \textbf{89.3} & \textbf{92.6} & \textbf{89.1} & \textbf{86.2} \\
\bottomrule
\end{tabular}
\end{table}

\FloatBarrier
\subsection{Additional Component Analysis on Food Safety Regulations}
\label{app:food-ablation}

We additionally report Food Safety Regulations component ablations under the final pipeline. All ablation variants score below the full CWAGraph result. The \textbf{LCS Only} variant follows the same text-only setup described above.

\begin{table}[!htbp]
\centering
\caption{Additional Food Safety Regulations component ablations under the final pipeline.}
\label{tab:food-ablation}
\small
\setlength{\tabcolsep}{6pt}
\begin{tabular}{lcccc}
\toprule
Variant & Task-Macro Score & Easy Acc. & Medium F1 & Hard Acc. \\
\midrule
\textbf{CWAGraph} & 64.3 & 81.5 & 65.7 & 45.7 \\
w/o Peer & 60.3 & 80.2 & 62.2 & 38.6 \\
w/o LCS Resolution & 41.6 & 59.3 & 44.0 & 21.4 \\
LCS Only & 22.7 & 44.4 & 10.9 & 12.9 \\
w/o CWA Retrieval & 16.5 & 27.2 & 9.5 & 12.9 \\
\bottomrule
\end{tabular}
\end{table}

\FloatBarrier
\subsection{Food Safety Regulations Oracle CWA}
\label{app:food-oracle}

As a supplementary diagnostic upper bound, we also evaluate Food Safety Regulations oracle settings that replace the extracted $H,P$ layer, the extracted $C$ records, or both.

\begin{table}[!htbp]
\centering
\caption{Supplementary oracle CWA results on Food Safety Regulations. Oracle $H,P$ replaces the extracted hierarchy-peer layer, Oracle $C$ replaces the extracted complement records, and Oracle Full CWA replaces both, while keeping the rest of the pipeline unchanged.}
\label{tab:food-oracle}
\small
\setlength{\tabcolsep}{6pt}
\begin{tabular}{lcccc}
\toprule
Variant & Task-Macro Score & Easy Acc. & Medium F1 & Hard Acc. \\
\midrule
CWAGraph & 64.3 & 81.5 & 65.7 & 45.7 \\
Oracle $H,P$ & 73.8 & 85.2 & 86.1 & 50.0 \\
Oracle $C$ & 67.7 & 81.5 & 70.1 & 51.4 \\
Oracle Full CWA & \textbf{75.6} & \textbf{85.2} & \textbf{87.3} & \textbf{54.3} \\
\bottomrule
\end{tabular}
\end{table}

\FloatBarrier
\subsection{Retrieval Diagnostics at Medium and Hard Levels}
\label{app:retrieval-diagnostics-medium-hard}

The main text reports Easy-level Hit@K. The table below complements that analysis with retrieval hit rates for Medium and Hard questions, using the same semantic Hit@K judge and the same retrieved evidence units as the main retrieval diagnostic.

\begin{table}[!htbp]
\centering
\caption{Retrieval diagnostics at Medium and Hard levels.}
\label{tab:medium-hard-hitk}
\small
\setlength{\tabcolsep}{4pt}
\begin{tabular}{clrrrr}
\toprule
Source Domain & Method & Med. Hit@1 & Med. Hit@5 & Hard Hit@1 & Hard Hit@5 \\
\midrule
\multirow{7}{*}{Technical Manuals} & \cellcolor{chunkbg}Naive RAG & \cellcolor{chunkbg}30.3 & \cellcolor{chunkbg}42.7 & \cellcolor{chunkbg}15.4 & \cellcolor{chunkbg}35.4 \\
 & \cellcolor{chunkbg}Agentic RAG & \cellcolor{chunkbg}30.3 & \cellcolor{chunkbg}42.7 & \cellcolor{chunkbg}15.4 & \cellcolor{chunkbg}35.4 \\
 & \cellcolor{chunkbg}Long-Context & \cellcolor{chunkbg}69.7 & \cellcolor{chunkbg}91.0 & \cellcolor{chunkbg}58.2 & \cellcolor{chunkbg}90.9 \\
 & LightRAG & 15.7 & 49.4 & 10.8 & 44.6 \\
 & GraphRAG & 12.4 & 33.7 & 12.3 & 26.2 \\
 & HopRAG & 13.5 & 50.6 & 15.4 & 35.4 \\
 & HippoRAG & 39.3 & 60.7 & 30.8 & 55.4 \\
\midrule
\multirow{7}{*}{Food Safety Regulations} & \cellcolor{chunkbg}Naive RAG & \cellcolor{chunkbg}15.2 & \cellcolor{chunkbg}57.0 & \cellcolor{chunkbg}42.9 & \cellcolor{chunkbg}72.9 \\
 & \cellcolor{chunkbg}Agentic RAG & \cellcolor{chunkbg}13.9 & \cellcolor{chunkbg}57.0 & \cellcolor{chunkbg}42.9 & \cellcolor{chunkbg}72.9 \\
 & \cellcolor{chunkbg}Long-Context & \cellcolor{chunkbg}30.4 & \cellcolor{chunkbg}82.3 & \cellcolor{chunkbg}37.1 & \cellcolor{chunkbg}82.9 \\
 & LightRAG & 16.5 & 65.8 & 37.1 & 80.0 \\
 & GraphRAG & 28.7 & 43.8 & 21.4 & 42.9 \\
 & HopRAG & 30.0 & 58.8 & 57.1 & 78.6 \\
 & HippoRAG & 35.0 & 67.5 & 52.9 & 81.4 \\
\bottomrule
\end{tabular}
\end{table}

\FloatBarrier
\subsection{Shared-Corpus Comparison on Multi-hop QA}
\label{app:hotpotqa-pilot}

To test whether CWAGraph remains competitive outside LCS-style questions, we compare it with chunk-based, long-context, and graph-based baselines on two multi-hop QA benchmarks under a shared-corpus protocol. For HotpotQA~\citep{yang2018hotpotqa}, we uniformly sample 200 questions from the distractor dev set and build one corpus from the deduplicated union of their context passages (1,995 passages). For 2WikiMultiHopQA~\citep{ho2020constructing}, we sample 200 questions in the same way (1,478 passages). We use \texttt{deepseek-v4-flash} as backbone; embeddings use \texttt{text-embedding-3-large}. We report LLM-judge accuracy together with the standard EM and F1.

The context budget is 4k tokens for all methods except Long-Context, which uses 16k tokens, keeping the 4:1 ratio of the main experiments. Open-domain passages rarely state LCSs: on the HotpotQA corpus, CWAGraph extracts 121 complement candidates, of which 86 pass verification. CWAGraph therefore gives the CWA block a less token budget at most 400 tokens.

\begin{table}[!htbp]
\centering
\caption{Shared-corpus comparison on 200 HotpotQA and 200 2WikiMultiHopQA questions. Acc. is measured by an LLM judge; EM and F1 follow the standard definitions. Long-Context uses a 16k-token budget; all other methods use 4k tokens.}
\label{tab:hotpotqa-pilot}
\small
\setlength{\tabcolsep}{6pt}
\begin{tabular}{lcccccc}
\toprule
 & \multicolumn{3}{c}{HotpotQA} & \multicolumn{3}{c}{2WikiMultiHopQA} \\
\cmidrule(lr){2-4}\cmidrule(lr){5-7}
Method & Acc. & EM & F1 & Acc. & EM & F1 \\
\midrule
Naive RAG & 84.5 & 62.5 & 77.5 & 52.5 & 43.5 & 49.6 \\
Long-Context & 80.0 & 59.0 & 72.1 & 45.0 & 38.0 & 41.8 \\
LightRAG & 79.5 & 60.0 & 73.8 & 47.5 & 39.0 & 43.9 \\
HippoRAG & 79.0 & 59.5 & 72.9 & 62.0 & 53.0 & 57.8 \\
CWAGraph & \textbf{85.5} & \textbf{65.0} & \textbf{78.6} & \textbf{64.5} & \textbf{54.5} & \textbf{59.6} \\
\bottomrule
\end{tabular}
\end{table}

On HotpotQA and 2WikiMultiHopQA, CWAGraph obtains the highest accuracy, EM, and F1. CWAGraph thus remains competitive with the strongest baselines on standard multi-hop QA. 

\FloatBarrier
\subsection{Backbone and Judge Robustness}
\label{app:backbone}

All main experiments use GPT-5.2 for construction, generation, and judging. To check that the gains do not depend on this model, we rerun CWAGraph on SetQA Technical Manuals with two models from other families: Deepseek-v4-flash and Claude Sonnet 4.6, keeping prompts and pipeline code unchanged. Easy and Hard answers are scored by exact matching; Medium Set-F1 is scored by LLM.

\begin{table}[!htbp]
\centering
\caption{CWAGraph with different backbones}
\label{tab:backbone}
\small
\setlength{\tabcolsep}{7pt}
\begin{tabular}{lcccc}
\toprule
Backbone & Task-Macro Score & Easy Acc. & Medium F1 & Hard Acc. \\
\midrule
CWAGraph (GPT-5.2) & 77.8 & 92.6 & 64.0 & 76.9 \\
CWAGraph (Claude Sonnet 4.6) & 84.5 & 99.1 & 85.2 & 69.2 \\
CWAGraph (\texttt{deepseek-v4-flash}) & 72.4 & 97.2 & 61.5 & 58.5 \\
\midrule
LightRAG (GPT-5.2) & 37.5 & 54.6 & 19.5 & 38.5 \\
\bottomrule
\end{tabular}
\end{table}

Replacing GPT-5.2 with a different-family model does not lower the Task-Macro Score (84.5 vs.\ 77.8). The weaker \texttt{deepseek-v4-flash} loses 5.4 points (72.4 vs.\ 77.8) and stays 34.9 points above LightRAG, the strongest baseline on Technical Manuals.

\FloatBarrier
\definecolor{casecontextbg}{HTML}{F8F8F8}
\definecolor{caseexplainbg}{HTML}{FFF8F2}
\definecolor{caseframe}{HTML}{8A8A8A}
\definecolor{caseerror}{HTML}{B00020}

\newtcolorbox{casecontextbox}[1]{
  enhanced,
  breakable,
  colback=casecontextbg,
  colframe=caseframe,
  title=\textbf{#1},
  fonttitle=\small,
  fontupper=\small,
  boxrule=0.5pt,
  arc=2pt,
  left=6pt,
  right=6pt,
  top=5pt,
  bottom=5pt,
  before skip=6pt,
  after skip=6pt
}

\newtcolorbox{caseexplainbox}[1]{
  enhanced,
  breakable,
  colback=caseexplainbg,
  colframe=caseerror!45,
  title=\textbf{#1},
  fonttitle=\small,
  fontupper=\small,
  boxrule=0.5pt,
  arc=2pt,
  left=6pt,
  right=6pt,
  top=5pt,
  bottom=5pt,
  before skip=6pt,
  after skip=6pt
}

\newcommand{\caseopen}[1]{{\ttfamily\textless #1\textgreater}}
\newcommand{\caseclose}[1]{{\ttfamily\textless/#1\textgreater}}
\newcommand{\casemissing}[1]{\textcolor{caseerror}{#1}}

\section{Case Study}
\label{app:case-study}

We inspect representative CWAGraph errors to identify which step failed. The answer context is exactly what the generator receives. The graph or scope box is used only for analysis and is not included in the generation prompt.

Across both source domains, CWAGraph produces roughly 170 predictions with non-perfect scores. Through manual inspection of 100 sampled errors from this pool, we find that most samples fall into four recurring error types: missing hierarchy children, missing entity-to-LCS links, near-miss retrieval, and answer composition errors when the context already contains the needed evidence.

The four cases below give one representative example for each type.

\subsection{Case 1: Incomplete Hierarchy for Scope Closure}
\label{app:case-hp-miss}

\paragraph{Recurring trigger.}
This error appears when the complement is retrieved correctly, but descendant closure is computed over an incomplete hierarchy. In technical manuals, hierarchy is often carried by section headings, table continuation, or cross references. When the parent context lies outside the chunk or is only implicit in the document, chunk-local hierarchy-peer extraction can miss leaf entities even when the LCS is correctly extracted.

\paragraph{Question.}
In the \texttt{S5732-H} series, which product models support both VXLAN and wireless IPv4 multicast access?

\paragraph{Gold.}
\{\texttt{S5732-H24S6Q}, \texttt{S5732-H24UM2C}, \texttt{S5732-H24UM2CC}, \texttt{S5732-H48S6Q}, \texttt{S5732-H48UM2C}, \texttt{S5732-H48UM2CC}, \texttt{S5732-H48XUM2CC}\}

\paragraph{Prediction.}
\{\texttt{S5732-H24S6Q}, \texttt{S5732-H24UM2CC}, \texttt{S5732-H48S6Q}, \texttt{S5732-H48UM2CC}, \texttt{S5732-H48XUM2CC}\}

\begin{casecontextbox}{Answer context}
\caseopen{Constraint}\\
\hspace*{1em}\caseopen{Hierarchy+Peer}\\
\hspace*{1em}\ldots\\
\hspace*{1em}\caseopen{Complement}\\
\hspace*{1em}\textbf{Only the following models support wireless IPv4 multicast access:}\\
\hspace*{1em}\textbf{\ldots, \texttt{S5732-H}, \texttt{S5732-H-K}, \ldots}\\[2pt]
\hspace*{1em}\textbf{Only the following models support VXLAN:}\\
\hspace*{1em}\textbf{\ldots, \texttt{S5732-H}, \texttt{S5732-H-K}, \ldots}\\
\caseclose{Constraint}\\[3pt]
\caseopen{OWA}\\
\hspace*{1em}\ldots\\
\caseclose{OWA}\\[3pt]
\caseopen{Chunk}\\
\hspace*{1em}\ldots\\
\caseclose{Chunk}
\end{casecontextbox}

\begin{caseexplainbox}{Graph / scope explanation}
\texttt{S5732-H}\\
\hspace*{1em}\texttt{|-- S5732-H24S6Q}\\
\hspace*{1em}\casemissing{\texttt{|-- S5732-H24UM2C}}\hspace*{0.5em}\casemissing{[missing]}\\
\hspace*{1em}\texttt{|-- S5732-H24UM2CC}\\
\hspace*{1em}\texttt{|-- S5732-H48S6Q}\\
\hspace*{1em}\casemissing{\texttt{|-- S5732-H48UM2C}}\hspace*{0.5em}\casemissing{[missing]}\\
\hspace*{1em}\texttt{|-- S5732-H48UM2CC}\\
\hspace*{1em}\texttt{|-- S5732-H48XUM2CC}
\end{caseexplainbox}

The retrieved complement records are sufficient: both relevant LCS records name \texttt{S5732-H} as an in-scope family. The error occurs when this family is unfolded through the extracted hierarchy. Because two descendants are missing from the closure, the resolved scope misses two models before generation starts. The case illustrates a construction-side limitation rather than a retrieval failure.

\subsection{Case 2: Missing Entity Addressing for a Resolved LCS}
\label{app:case-entity-addressing}

\paragraph{Recurring trigger.}
This error appears when a resolved LCS is stored under one entity name, but the question is anchored at a more specific entity under a nearby category. Here, the LCS is linked to \texttt{cheese} under \texttt{dairy and dairy products}, while the query entity \texttt{whey-protein cheese} is under \texttt{cheese / processed-cheese products and analogues}. The two branches are semantically close, but they are not connected in $A_{C\leftrightarrow E}$. As a result, entity-anchored retrieval cannot reach the LCS from the query entity.

\paragraph{Question.}
Is whey-protein cheese allowed to use propylene glycol alginate?

\paragraph{Gold.}
Yes.

\paragraph{Prediction.}
Unknown.

\begin{casecontextbox}{Answer context}
\caseopen{Constraint}\\
\hspace*{1em}semantic hit: fat-emulsion products may use propylene glycol alginate.\\[2pt]
\hspace*{1em}\textbf{Resolved complement: dairy and dairy products may use}\\
\hspace*{1em}\textbf{propylene glycol alginate, except pasteurized milk,}\\
\hspace*{1em}\textbf{sterilized milk, fermented milk, milk powder / cream powder, and cream.}\\
\caseclose{Constraint}\\[3pt]
\caseopen{OWA}\\
\hspace*{1em}\ldots\\
\caseclose{OWA}\\[3pt]
\caseopen{Chunk}\\
\hspace*{1em}\ldots\\
\caseclose{Chunk}
\end{casecontextbox}

\begin{caseexplainbox}{Complement state}
\texttt{resolved complement c*:}\\
\hspace*{1em}\texttt{scope = dairy and dairy products}\\
\hspace*{1em}\texttt{predicate = propylene glycol alginate is allowed}\\
\hspace*{1em}\texttt{exceptions = milk / fermented milk / milk powder / cream}\\[3pt]
\texttt{scope tree used by c*:}\\
\hspace*{1em}\texttt{dairy and dairy products}\\
\hspace*{1em}\texttt{|-- cheese}\\
\hspace*{1em}\texttt{|-- milk}\\
\hspace*{1em}\texttt{|-- fermented milk}\\
\hspace*{1em}\texttt{|-- milk powder / cream powder}\\
\hspace*{1em}\texttt{|-- cream}\\[2pt]
\texttt{stored entity key for covered cheese products = cheese}
\end{caseexplainbox}

\begin{caseexplainbox}{Query-anchor state}
\texttt{query anchor e = whey-protein cheese}\\[2pt]
\texttt{query-side category path:}\\
\hspace*{1em}\texttt{cheese / processed-cheese products and analogues}\\
\hspace*{1em}\texttt{|-- whey-protein cheese}\\[3pt]
\texttt{alias comparison:}\\
\hspace*{1em}\texttt{stored key from c*: cheese}\\
\hspace*{1em}\texttt{query key: whey-protein cheese}\\
\hspace*{1em}\texttt{semantic relation: query key is a finer cheese item}\\[2pt]
\casemissing{\texttt{observed index: cheese -> c*, but whey-protein cheese -> no c*}}\hspace*{0.5em}\casemissing{[missing]}\\
\casemissing{\texttt{missing A[C,E]: (c*, whey-protein cheese)}}\hspace*{0.5em}\casemissing{[missing]}
\end{caseexplainbox}

The answer should be yes: whey-protein cheese is a cheese item within the dairy scope and is not one of the excluded categories. The failure is in $A_{C\leftrightarrow E}$. The CWA record is attached to \texttt{cheese}, but the query starts from \texttt{whey-protein cheese}, whose parent is a similar cheese category rather than the same \texttt{cheese} node. Because this granularity mismatch is not bridged, $A_{C\leftrightarrow E}$ contains \texttt{cheese -> c*} but not \texttt{whey-protein cheese -> c*}.

\subsection{Case 3: Scope--Predicate Retrieval Miss}
\label{app:case-retrieval-miss}

\paragraph{Recurring trigger.}
This error appears when retrieval returns evidence that matches only part of the question. In dense food-additive tables, many rows share the same additive, and many rows share the same food category. The retrieved records may contain phosphate rules for other foods and cheese-analogue rules for other additives, while missing the record that combines cheese analogue with phosphates.

\paragraph{Question.}
Is cheese analogue allowed to use phosphates?

\paragraph{Gold.}
Yes.

\paragraph{Prediction.}
Unknown.

\begin{casecontextbox}{Answer context}
\caseopen{Constraint}\\
\hspace*{1em}Retrieved top evidence:\\
\hspace*{1em}CWA\#1 wheat-flour phosphate rule\\
\hspace*{1em}CWA\#2 miscellaneous-grain phosphate rule\\
\hspace*{1em}CWA\#3 oil-product phosphate rule\\
\hspace*{1em}CWA\#4 cheese-analogue rule for \textbf{KCl}, not phosphates\\
\hspace*{1em}CWA\#5 frozen-drink phosphate rule\\[2pt]
\hspace*{1em}\casemissing{Missing from top evidence: dairy-scope phosphate rule for cheese analogue.}\\
\caseclose{Constraint}\\[3pt]
\caseopen{OWA}\\
\hspace*{1em}\ldots\\
\caseclose{OWA}\\[3pt]
\caseopen{Chunk}\\
\hspace*{1em}\ldots\\
\caseclose{Chunk}
\end{casecontextbox}

\begin{caseexplainbox}{Retrieved CWA state}
\texttt{cheese analogue}\\
\hspace*{1em}\texttt{|-- retrieved: KCl rule}\\
\hspace*{1em}\casemissing{\texttt{|-- missing: phosphate rule}}
\end{caseexplainbox}

The retrieved evidence is close but not enough. Some records are about phosphates, and one is about cheese analogue, but no retrieved record says that phosphates are allowed for cheese analogue. The missing row is the only one needed to answer yes, so the generator returns unknown.

\subsection{Case 4: Answer Composition Failure}
\label{app:case-composition-failure}

\paragraph{Recurring trigger.}
This error appears even when the context contains all needed evidence. The model must combine two retrieved facts: the device supports DHCP Snooping, and it also supports NAC. Since the question asks whether the device supports DHCP Snooping and does not support NAC, the correct answer is no.

\paragraph{Question.}
Does \texttt{S5720-28X-PWR-LI-ACF} satisfy: supports DHCP Snooping and does not support NAC?

\paragraph{Gold.}
No.

\paragraph{Prediction.}
Unknown.

\begin{casecontextbox}{Answer context}
\caseopen{Constraint}\\
\hspace*{1em}\textbf{CWA\#1: all relevant \texttt{S300/S500/S2700/S5700/S6700} models support DHCP Snooping,}\\
\hspace*{1em}\textbf{except \texttt{S5751-L}, \texttt{S5731-L}, \texttt{S5731S-L}.}\\[2pt]
\hspace*{1em}\textbf{CWA\#4: all relevant \texttt{S300/S500/S2700/S5700/S6700} models support NAC traditional mode,}\\
\hspace*{1em}\textbf{except \texttt{S5751-L}, \texttt{S5731-L}, \texttt{S5731S-L}.}\\
\caseclose{Constraint}\\[3pt]
\caseopen{OWA}\\
\hspace*{1em}\ldots\\
\caseclose{OWA}\\[3pt]
\caseopen{Chunk}\\
\hspace*{1em}\ldots\\
\caseclose{Chunk}
\end{casecontextbox}

\begin{caseexplainbox}{CWA layer state}
\texttt{S5720-28X-PWR-LI-ACF}\\
\hspace*{1em}\texttt{|-- supports: DHCP Snooping}\\
\hspace*{1em}\texttt{|-- supports: NAC traditional mode}
\end{caseexplainbox}

Here the CWA evidence is complete. The queried model is covered by the DHCP Snooping record and also by the NAC record. Since the question asks whether the model supports DHCP Snooping and does not support NAC, the correct answer is false. The remaining failure is therefore in answer composition, not in CWA layer construction or retrieval.

\subsection{Summary}
\label{app:case-study-summary}

These examples show four main failure types: missing children in hierarchy closure, missing entity-to-LCS links, near-miss retrieval, and answer composition errors after correct retrieval. In many cases, the LCS text is already present. The harder parts are linking it to the right scope, making it reachable from covered entities, retrieving the exact record, and using the retrieved facts correctly.

\FloatBarrier
\section{Prompts}
\label{app:prompt-templates}

This section reports the prompt templates that correspond to the method and evaluation protocol described in the paper. Recent work has studied the role of reasoning quality in in-context demonstrations~\citep{mei2026good}. The few-shot examples used at extraction time are unrelated to either source corpus, therefore not leaking benchmark content. 

\subsection{Graph Extraction Prompt}
\label{app:prompt-extraction}

\begin{promptbox}{Graph Extraction Prompt}
\textbf{Role.}\quad You are a knowledge graph extractor.

\medskip
\textbf{Task.}\quad Extract entities, relations, and constraints from the input text.

\medskip
\textbf{Definitions.}
\begin{itemize}
    \item \textbf{Entity}: an exact name from the original text, with a short description and an entity type from the domain vocabulary.
    \item \textbf{Relation}: a direct and explicit positive binary fact between two entities.
    \item \textbf{Hierarchy constraint}: a subset relation written as \texttt{A,in,B}, where \texttt{A} is the child and \texttt{B} is the parent.
    \item \textbf{Peer constraint}: a same-granularity relation written as \texttt{A,peer,B}, where \texttt{A} and \texttt{B} are sibling-level entities under a shared parent or compared against each other.
    \item \textbf{Complement constraint}: a predicate-bearing local partition with fields \texttt{predicate}, \texttt{universe\_scope}, \texttt{boundary\_scope}, and \texttt{self\_contained\_LCS}.
\end{itemize}

\textbf{Entity rules.}
\begin{itemize}
    \item Preserve original entity names; do not use pronouns or referring expressions as entity names.
    \item Prefer definitions from the original text for \texttt{entity\_description}.
    \item If the text gives no definition, use only a minimal contextual description or type label.
    \item Do not introduce external knowledge or restate hierarchy relations in entity descriptions.
\end{itemize}

\textbf{Relation rules.}
\begin{itemize}
    \item Extract only direct, explicit binary facts.
    \item Decompose n-ary statements into binary relations.
    \item Do not use relation records to express membership; use hierarchy instead.
\end{itemize}

\textbf{Constraint rules.}
\begin{itemize}
    \item Write hierarchy edges in child-to-parent direction, even when the source text is parent-to-child.
    \item Extract peer from coordination, comparison, sibling-list, or same-category wording that indicates same granularity; do not extract peer from mere co-occurrence.
    \item Extract complement only when the text defines whether a predicate applies within a local scope; identify the predicate, full universe scope, and explicitly named boundary scope.
    \item Positive inclusion lists are hierarchy or relation evidence, not complement evidence, unless they explicitly close an applicability boundary.
    \item Make the \texttt{self\_contained\_LCS} standalone. Replace pronouns and local references with concrete nouns from the chunk context; if this is impossible, do not extract the constraint.
\end{itemize}

\textbf{Output schema.}\quad Fields in each record are separated by \texttt{<|\#|>}.
\par\smallskip
\begin{itemize}
    \raggedright
    \item \texttt{entity}: \texttt{entity\_name}; \texttt{entity\_description}; \texttt{entity\_type}.
    \item \texttt{relation}: \texttt{source\_entity}; \texttt{target\_entity}; \texttt{relationship\_keywords}; \texttt{relationship\_description}.
    \item \texttt{constraint / hierarchy}: \texttt{A,in,B}; \texttt{description}; \texttt{constraint\_confidence}; \texttt{type\_A}; \texttt{type\_B}; \texttt{type\_confidence}.
    \item \texttt{constraint / peer}: \texttt{A,peer,B}; \texttt{description}; \texttt{constraint\_confidence}; \texttt{type\_A}; \texttt{type\_B}; \texttt{type\_confidence}.
    \item \texttt{constraint / complement}: \texttt{predicate}; \texttt{universe\_scope}; \texttt{boundary\_scope}; \texttt{self\_contained\_LCS}; \texttt{constraint\_confidence}.
\end{itemize}

\medskip
\textbf{Runtime fields.}\quad Domain configuration: \{domain\_config\}; examples: \{few\_shot\}; input segment: \{segment\_text\}. After finishing, output \texttt{<|COMPLETE|>}.
\end{promptbox}

\subsection{Grounding Disambiguation Prompt}
\label{app:prompt-grounding}

\begin{promptbox}{Grounding Disambiguation Prompt}
\textbf{Role.}\quad You resolve ambiguous entity names against the current hierarchy.

\medskip
\textbf{Task.}\quad For each ambiguous name mentioned by a constraint, select all hierarchy candidates that are aliases or co-referential expressions of that name.

\medskip
\textbf{Rules.}
\begin{itemize}
    \item Zero or more candidates may be selected.
    \item Do not select a candidate merely because it is related, nearby, a parent, or a child.
    \item If no candidate is an alias or co-reference, return \texttt{null} for that name.
\end{itemize}

\textbf{Input.}
\par\smallskip
{\ttfamily
Constraint: \{desc\}\\
Already resolved entities: \{unambiguous\}\\
Ambiguous names and candidates: \{ambiguous\}
}

\medskip
\textbf{Output.}\quad Return JSON only: \texttt{\{"name1": ["cand\_a", "cand\_b"], "name2": null\}}.
\end{promptbox}

\subsection{Peer-Guided Pruning Prompt}
\label{app:prompt-peer-pruning}

\begin{promptbox}{Peer-Guided Pruning Prompt}
\textbf{Role.}\quad You perform peer-guided pruning for local hierarchy resolution.

\medskip
\textbf{Task.}\quad We extracted two kinds of relations from the documents: membership \texttt{A,in,B}, where \texttt{A} is a sub-member or subclass of \texttt{B}, and same-level peer \texttt{A,peer,B}, where \texttt{A} and \texttt{B} are peers under the same parent. When a peer relation contradicts the hierarchy, decide which involved relations should be deleted so that the local hierarchy remains consistent.

\medskip
\textbf{Conflict input.}
\par\smallskip
{\ttfamily
A: \{a\}\\
\quad hierarchy path: \{a\_path\}\\
\quad direct parent: \{a\_parent\}\\[0.4em]
B: \{b\}\\
\quad hierarchy path: \{b\_path\}\\
\quad direct parent: \{b\_parent\}\\[0.4em]
Triggered peer relation:\\
\quad \{a\},peer,\{b\} (occurrence=\{occ\}) description: \{peer\_desc\}\\[0.4em]
All membership relations involving A or B, numbered H1..Hn:\\
\{related\_h\}\\[0.4em]
All peer relations involving A or B, numbered P1..Pn:\\
\{related\_p\}
}

\medskip
\textbf{Output.}\quad Return strict JSON only:
\par\smallskip
{\ttfamily
\{\\
\quad "delete\_hierarchy": ["<membership triple verbatim>", ...],\\
\quad "delete\_peer": ["<peer triple verbatim>", ...],\\
\quad "reason": "<one sentence>"\\
\}
}

Triples are written as \texttt{a,in,b} or \texttt{a,peer,b}, without occurrence count or description. Return two empty arrays if nothing should be deleted.
\end{promptbox}

\subsection{Query Entity Parsing Prompt}
\label{app:prompt-entity}

\begin{promptbox}{Query Entity Parsing Prompt}
\textbf{Role.}\quad You identify concrete entity names used to anchor retrieval.

\medskip
\textbf{Task.}\quad Extract the concrete entity names involved in the question.

\medskip
\textbf{Rules.}
\begin{itemize}
    \item Return only entity names that literally appear in the question.
    \item Do not return question words or modifier phrases.
    \item Usually do not return generic words; however, keep a category name, series name, or hierarchy phrase if it explicitly limits the answer scope.
    \item If there is no entity, return \texttt{[]}.
\end{itemize}

\textbf{Input.}\quad Question: \{question\}

\medskip
\textbf{Output.}\quad Return a strict JSON array, with no other text: \texttt{["entity\_1", "entity\_2", ...]}.
\end{promptbox}

\subsection{Answer Generation Prompt}
\label{app:prompt-generation}

\begin{promptbox}{Answer Generation Prompt}
\textbf{Role.}\quad You answer a closed-corpus QA item using only the retrieved information.

\medskip
\textbf{Task.}\quad Answer the question based on the provided context.

\medskip
\textbf{Input.}
\par\smallskip
{\ttfamily
\#\# Retrieved Information\\
\{context\}\\[0.4em]
\#\# Question\\
\{question\}\\[0.4em]
\{answer\_format\}
}

\medskip
\textbf{Answer formats.}
\begin{itemize}
    \item Easy-level: answer only \texttt{yes}, \texttt{no}, or \texttt{unknown}.
    \item Medium-level: list all items satisfying the condition as a JSON array.
    \item Hard-level: return only one integer.
\end{itemize}
\end{promptbox}

\subsection{Hit@K Retrieval Judge Prompt}
\label{app:prompt-hitk}

\begin{promptbox}{Hit@K Retrieval Judge Prompt}
\textbf{Role.}\quad You are judging retrieval recall.

\medskip
\textbf{Task.}\quad Find the earliest retrieved text that has the same meaning as any gold evidence description. Do not judge whether it answers the question. Do not require exact wording. Keyword overlap alone is not enough.

\medskip
\textbf{Input.}
\par\smallskip
{\ttfamily
Question:\\
\{question\}\\[0.4em]
Gold evidence descriptions:\\
\{golden\_desc\}\\[0.4em]
Ranked retrieved texts:\\
\{ranked\_texts\}
}

\medskip
\textbf{Output.}\quad Return only JSON: \texttt{\{"hit\_rank": 1|2|3|4|5|null, "reason": "short reason"\}}.
\end{promptbox}

\subsection{Set-Matching Evaluation Prompt}
\label{app:prompt-eval}

\begin{promptbox}{Set-Matching Evaluation Prompt}
\textbf{Role.}\quad You are a set-matching evaluator.

\medskip
\textbf{Task.}\quad Given a gold answer set and a predicted set, determine whether each predicted item refers to the same thing as an item in the gold set.

\medskip
\textbf{Input.}
\par\smallskip
{\ttfamily
\#\# Reference Context\\
\{context\}\\[0.4em]
\#\# Items to Evaluate\\
Gold answer: \{gt\_list\}\\
Prediction: \{pred\_list\}
}

\medskip
\textbf{Matching rules.}
\begin{itemize}
    \item Aliases, abbreviations, and additional modifiers are treated as matches; different categories are not matches.
    \item Each gold item can match at most one predicted item; matching is one-to-one.
    \item Prefer the closest literal match when multiple matches are possible.
    \item Use the context to judge ambiguous cases.
\end{itemize}

\textbf{Output.}\quad Return JSON only: \texttt{\{"tp": [[gt\_item, pred\_item], ...], "fp": [pred\_item, ...], "fn": [gt\_item, ...]\}}.
\end{promptbox}

\FloatBarrier
\section{LLM Usage}
\label{app:llm-usage}

We use LLMs for CWAGraph construction, baseline graph construction, query-time parsing, answer generation, Medium-level set matching, and Hit@K retrieval judging. This section reports the LLM token usage logged by each method's own build and retrieval pipelines, separated into \textbf{offline} construction and \textbf{online} retrieval/query processing. Notation: M = $10^{6}$ tokens, K = $10^{3}$ tokens.

\begin{table}[!htbp]
\centering
\caption{Offline construction LLM usage.}
\label{tab:offline-cost}
\scriptsize
\setlength{\tabcolsep}{5pt}
\begin{tabular}{llrrrr}
\toprule
Method & Source Domain & LLM Calls & LLM Input & LLM Output & Total LLM Tokens \\
\midrule
\textbf{CWAGraph} & Technical Manuals & 3,503 & 6.64M & 3.43M & 10.07M \\
\textbf{CWAGraph} & Food Safety Regulations & 3,876 & 7.42M & 5.28M & 12.70M \\
LightRAG & Technical Manuals & 1,384 & 4.73M & 3.00M & 7.73M \\
LightRAG & Food Safety Regulations & 2,427 & 7.86M & 3.86M & 11.71M \\
GraphRAG & Technical Manuals & 11,016 & 13.71M & 8.81M & 22.52M \\
GraphRAG & Food Safety Regulations & 6,883 & 9.65M & 6.82M & 16.47M \\
HopRAG & Technical Manuals & 5,156 & 6.33M & 0.94M & 7.28M \\
HopRAG & Food Safety Regulations & 5,341 & 7.41M & 1.81M & 9.22M \\
HippoRAG & Technical Manuals & 2,984 & 4.30M & 0.89M & 5.19M \\
HippoRAG & Food Safety Regulations & 4,917 & 6.60M & 2.18M & 8.78M \\
\bottomrule
\end{tabular}
\end{table}

CWAGraph offline LLM usage covers chunk-level joint extraction, complement parsing, and hierarchy-peer scope resolution. Baseline rows report the build-time token logs of each baseline's released implementation.

\begin{table}[!htbp]
\centering
\caption{Online retrieval/query LLM usage.}
\label{tab:online-cost}
\scriptsize
\setlength{\tabcolsep}{5pt}
\begin{tabular}{llrrrr}
\toprule
Method & Source Domain & LLM Calls & LLM Input & LLM Output & Total LLM Tokens \\
\midrule
\textbf{CWAGraph} & Technical Manuals & 439 & 102.1K & 6.8K & 109.0K \\
\textbf{CWAGraph} & Food Safety Regulations & 382 & 116.9K & 12.7K & 129.5K \\
LightRAG & Technical Manuals & 263 & 162.6K & 33.5K & 196.1K \\
LightRAG & Food Safety Regulations & 231 & 146.7K & 43.2K & 189.9K \\
GraphRAG & Technical Manuals & 0 & 0 & 0 & 0 \\
GraphRAG & Food Safety Regulations & 0 & 0 & 0 & 0 \\
HopRAG & Technical Manuals & 7,261 & 3.79M & 0.07M & 3.86M \\
HopRAG & Food Safety Regulations & 8,269 & 4.16M & 0.08M & 4.24M \\
HippoRAG & Technical Manuals & 310 & 901.8K & 13.5K & 915.3K \\
HippoRAG & Food Safety Regulations & 253 & 805.3K & 14.1K & 819.5K \\
\bottomrule
\end{tabular}
\end{table}

\FloatBarrier

\clearpage
\section*{NeurIPS Paper Checklist}

\begin{enumerate}

\item {\bf Claims}
    \item[] Question: Do the main claims made in the abstract and introduction accurately reflect the paper's contributions and scope?
    \item[] Answer: \answerYes{}
    \item[] Justification: The contributions claimed in the abstract and Section~\ref{sec:intro} (CWA layer for retrievable LCSs, the SetQA benchmark, consistent gains over baselines) match the experimental results in Section~\ref{sec:exp}.

\item {\bf Limitations}
    \item[] Question: Does the paper discuss the limitations of the work performed by the authors?
    \item[] Answer: \answerYes{}
    \item[] Justification: Discussed in Appendix~\ref{app:limitations}.

\item {\bf Theory assumptions and proofs}
    \item[] Question: For each theoretical result, does the paper provide the full set of assumptions and a complete (and correct) proof?
    \item[] Answer: \answerYes{}
    \item[] Justification: Propositions 1 and 2 are stated in Section~\ref{sec:prelim} with assumptions explicit; full proofs are in Appendix~\ref{app:proofs}.

    \item {\bf Experimental result reproducibility}
    \item[] Question: Does the paper fully disclose all the information needed to reproduce the main experimental results of the paper to the extent that it affects the main claims and/or conclusions of the paper (regardless of whether the code and data are provided or not)?
    \item[] Answer: \answerYes{}
    \item[] Justification: Method details are in Section~\ref{sec:method} and Appendix~\ref{app:method-pseudocode}; baseline configurations, evaluation protocol, prompts, and LLM usage are in Appendix~\ref{app:exp-details}, Appendix~\ref{app:prompt-templates}, and Appendix~\ref{app:llm-usage}.

\item {\bf Open access to data and code}
    \item[] Question: Does the paper provide open access to the data and code, with sufficient instructions to faithfully reproduce the main experimental results, as described in supplemental material?
    \item[] Answer: \answerYes{}
    \item[] Justification: An anonymized supplementary package provides the SetQA data, CWAGraph implementation, baseline/evaluation scripts, and reproduction instructions. The package will be made public after acceptance.

\item {\bf Experimental setting/details}
    \item[] Question: Does the paper specify all the training and test details (e.g., data splits, hyperparameters, how they were chosen, type of optimizer) necessary to understand the results?
    \item[] Answer: \answerYes{}
    \item[] Justification: Hyperparameters, retrieval settings, and the evaluation protocol are reported in Section~\ref{sec:exp-setup} and Appendix~\ref{app:exp-details}.

\item {\bf Experiment statistical significance}
    \item[] Question: Does the paper report error bars suitably and correctly defined or other appropriate information about the statistical significance of the experiments?
    \item[] Answer: \answerNo{}
    \item[] Justification: The main, ablation, and oracle tables report results from the
  saved final evaluation artifacts. We do not include explicit error bars or
  statistical significance tests; all per-question outputs and retrieval artifacts are
  retained for auditability.

\item {\bf Experiments compute resources}
    \item[] Question: For each experiment, does the paper provide sufficient information on the computer resources (type of compute workers, memory, time of execution) needed to reproduce the experiments?
    \item[] Answer: \answerYes{}
    \item[] Justification: The experiments use commodity CPU workers for orchestration and all LLM/embedding calls are made through the OpenAI API; no local GPU is required. Appendix~\ref{app:llm-usage} reports the dominant compute cost as per-method LLM token usage.
    
\item {\bf Code of ethics}
    \item[] Question: Does the research conducted in the paper conform, in every respect, with the NeurIPS Code of Ethics \url{https://neurips.cc/public/EthicsGuidelines}?
    \item[] Answer: \answerYes{}
    \item[] Justification: We have reviewed the NeurIPS Code of Ethics; our research conforms in every respect.

\item {\bf Broader impacts}
    \item[] Question: Does the paper discuss both potential positive societal impacts and negative societal impacts of the work performed?
    \item[] Answer: \answerYes{}
    \item[] Justification: The work supports closed-corpus question answering for documents such as regulations and technical manuals, which can aid compliance review and operator-facing decision support. A potential negative impact is over-reliance on retrieved answers in high-stakes settings; outputs should remain source-grounded decision support rather than final authority.
    
\item {\bf Safeguards}
    \item[] Question: Does the paper describe safeguards that have been put in place for responsible release of data or models that have a high risk for misuse (e.g., pre-trained language models, image generators, or scraped datasets)?
    \item[] Answer: \answerNA{}
    \item[] Justification: SetQA is constructed from publicly accessible technical documentation (Huawei S-series manuals) and a national standard (GB 2760). The benchmark contains no personal data, sensitive content, or material requiring controlled release.

\item {\bf Licenses for existing assets}
    \item[] Question: Are the creators or original owners of assets (e.g., code, data, models), used in the paper, properly credited and are the license and terms of use explicitly mentioned and properly respected?
    \item[] Answer: \answerYes{}
    \item[] Justification: The paper cites the baseline methods and identifies the public source corpora. The supplementary package contains our own implementation and evaluation scripts, and does not redistribute third-party baseline implementations. Source-corpus usage and OpenAI API usage are documented in the paper and appendix.

\item {\bf New assets}
    \item[] Question: Are new assets introduced in the paper well documented and is the documentation provided alongside the assets?
    \item[] Answer: \answerYes{}
    \item[] Justification: SetQA and the CWAGraph implementation are new assets. They are documented in the appendix and included in the anonymized supplementary package, with public release planned after acceptance.

\item {\bf Crowdsourcing and research with human subjects}
    \item[] Question: For crowdsourcing experiments and research with human subjects, does the paper include the full text of instructions given to participants and screenshots, if applicable, as well as details about compensation (if any)?
    \item[] Answer: \answerNA{}
    \item[] Justification: The paper does not involve crowdsourcing experiments or human-subject studies. Annotation was performed on publicly available documents to construct QA pairs, and no participant data was collected.

\item {\bf Institutional review board (IRB) approvals or equivalent for research with human subjects}
    \item[] Question: Does the paper describe potential risks incurred by study participants, whether such risks were disclosed to the subjects, and whether Institutional Review Board (IRB) approvals (or an equivalent approval/review based on the requirements of your country or institution) were obtained?
    \item[] Answer: \answerNA{}
    \item[] Justification: Annotation involved multiple expert annotators reviewing publicly available technical and regulatory documents to construct QA pairs. No personal data or sensitive material was involved, and IRB approval was not required for this kind of low-risk text annotation under our institution's policies.

\item {\bf Declaration of LLM usage}
    \item[] Question: Does the paper describe the usage of LLMs if it is an important, original, or non-standard component of the core methods in this research? Note that if the LLM is used only for writing, editing, or formatting purposes and does \emph{not} impact the core methodology, scientific rigor, or originality of the research, declaration is not required.
    \item[] Answer: \answerYes{}
    \item[] Justification: GPT-5.2 is used for SetQA candidate extraction, CWAGraph construction, baseline graph/query processing where applicable, answer generation, and judging; described in Section~\ref{sec:method} and Appendix~\ref{app:llm-usage}.

\end{enumerate}

\end{document}